\pdfoutput=1
\documentclass[letterpaper]{article} % DO NOT CHANGE THIS
\usepackage{aaai2027} % DO NOT CHANGE THIS (switched from [submission] for camera-ready)
\usepackage[hyphens]{url} % DO NOT CHANGE THIS
\usepackage{graphicx} % DO NOT CHANGE THIS
\usepackage{natbib} % DO NOT CHANGE THIS AND DO NOT ADD ANY OPTIONS TO IT
\usepackage{caption} % DO NOT CHANGE THIS AND DO NOT ADD ANY OPTIONS TO IT
\usepackage{booktabs}
\usepackage{amsmath}
\usepackage{amssymb}
\newcommand{\inlineglyph}[1]{\raisebox{-0.18ex}{\includegraphics[height=1.45ex]{#1}}}
\newcommand{\glyphZi}{\inlineglyph{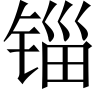}}
\newcommand{\glyphDian}{\inlineglyph{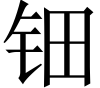}}
\newcommand{\glyphJin}{\inlineglyph{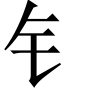}}
\newcommand{\glyphTian}{\inlineglyph{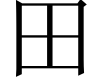}}
\newcommand{\glyphChuan}{\inlineglyph{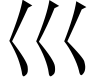}}
\newcommand{\glyphKou}{\inlineglyph{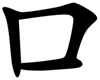}}

\title{A Radical Is Where It Sits: Slot-Bound Visual-Structural Modeling for Zero-Shot Chinese Character Recognition}
\author{
    Jiayu Wang,
    Haoyang Fan,
    Jin Qian,
    Haipeng Zhang\corresponding
}
\affiliations{
    School of Information Science and Technology, ShanghaiTech University\\
    \{wangjy32025, fanhy2026, qianjin2023, zhanghp\}@shanghaitech.edu.cn
}

\nocopyright
\begin{document}
\maketitle

\begin{abstract}
Zero-shot Chinese character recognition faces two long-standing difficulties: the candidate space is enormous, and most characters are rare, leaving little or no training data. Both motivate decomposing characters into shared radicals, so that unseen characters can be recognized from radicals learned in common ones. Existing methods, however, do not bind a candidate's structural slots to image regions, ignoring that a radical's visual form is tightly coupled with the slot it occupies: the radical \glyphTian{} fills the entire right side of \glyphDian{} but only the right-bottom slot of \glyphZi{}, and its appearance changes accordingly. Without this binding, neither difficulty is fully resolved: radical representations are imprecise, and whole-character matching drifts toward visually similar candidates when a local region degrades. We propose IDS-guided Align, Aggregate, and Disambiguate (IDS-AAD), which restores this coupling. \emph{Align} binds each IDS slot to its own image region, recovering the form and position link. Since radicals recur across characters, \emph{Aggregate} merges each radical into one shared prototype while typed edges preserve slot information in message passing, so unseen characters inherit trained prototypes. \emph{Disambiguate} then turns these slot-wise similarities into label-free probabilities and, under a structural prior from the character's composition, rescores candidates on the few positions where look-alike characters actually differ. IDS-AAD raises average handwritten zero-shot accuracy from \textbf{61.62\%} (re-implemented GRSTR) to \textbf{67.73\%}, retains its gains under localized corruption, and improves practical rare-character and line-OCR recognition. We release our code, models, and extended version at \url{https://github.com/ZhangDataLab/IDS-AAD}.
\end{abstract}

\section{Introduction}

\begin{figure*}[t]
\centering
\includegraphics[width=0.97\textwidth]{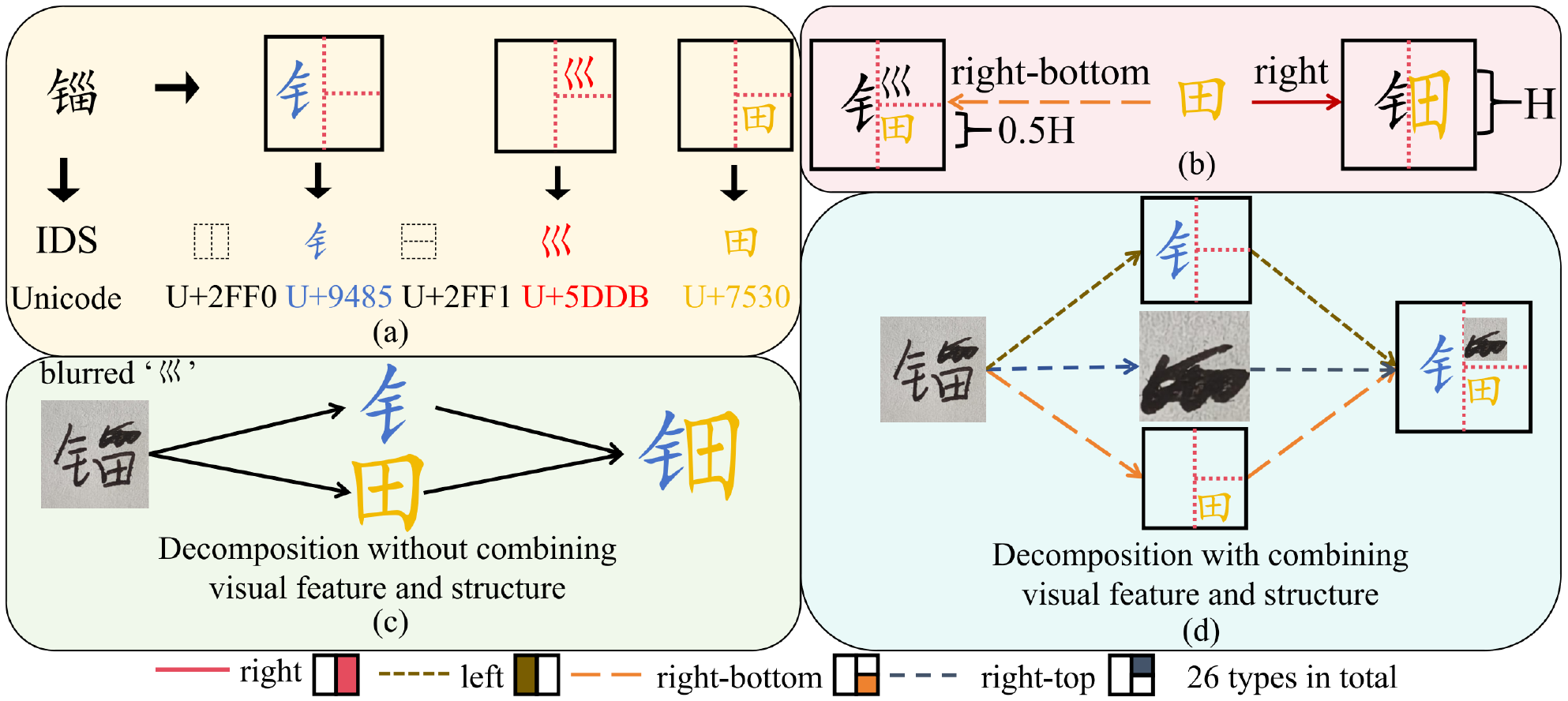}
\caption{Motivation for visual-structural alignment. (a) An Ideographic Description Sequence (IDS) describes a character by the code points (Unicode identifiers) of its radicals and the operators that arrange them. (b) The visual form of the same radical \glyphTian{} changes with its structural slot: it occupies the right-bottom slot of \glyphZi{} but the entire right side of \glyphDian{}. (c) Without binding radicals to slots, blurring the right-top radical \glyphChuan{} leaves only \glyphJin{} and \glyphTian{}, causing \glyphZi{} to drift toward \glyphDian{}. (d) Slot-aware decomposition preserves the right-top position, attributes the degraded evidence to \glyphChuan{}, and recovers \glyphZi{}. Colored edges denote structural slots.}
\label{fig:intro_combined}
\end{figure*}

Chinese Character Recognition (CCR) matches an input image against a set of candidate characters, returning the candidate whose representation best fits the image. Two difficulties have long made this hard. \textbf{(1) The candidate space is enormous}: the GB18030-2022 standard encodes 97,680 characters~\cite{MOE2022GB18030,CESI2024GB18030Amendment}. \textbf{(2) Most characters are rare, lacking training data}: the distribution is long-tailed, so many classes have few or no labeled images~\cite{Wang2019RadicalAggregation,Li2024SideNet}. A model that memorizes whole-character appearance therefore cannot cover the characters it rarely or never sees during training---the \textbf{zero-shot} regime that this paper targets.

A natural way around this is to decompose characters into radicals: Chinese characters recombine a small, recurring radical set under a few spatial structures, and a single radical such as \glyphTian{} recurs across many characters (Figure~\ref{fig:intro_combined} (b))~\cite{Tao2019RadicalAware,Wang2022CompositionalGraph,Pan2023CHGAT,Li2023StrokeExtraction}. An unseen character usually consists of radicals already seen in others, so a model can learn radical appearance from common characters and reuse it where images are scarce~\cite{Cao2020HDE,Luo2023CUE}. Existing methods pursue this on both sides of the match: on the image side, DenseRAN~\cite{Wang2018DenseRAN} and SD~\cite{Chen2021Stroke} decode radicals or strokes from the image; on the candidate side, the composition is written as an \textbf{Ideographic Description Sequence (IDS)}, a string that lists a character's radicals together with the operators specifying how they are arranged (Figure~\ref{fig:intro_combined}(a)), which CCR-CLIP~\cite{Yu2023CCRCLIP} aligns as a linear description and FT-CLIP~\cite{Hong2025FTCLIP} and GRSTR~\cite{Dong2026GRSTR} as a formation tree or radical-structure graph.

We argue these two difficulties are compounded by a shared limitation: \textbf{a radical's identity and its structural position are inseparable, yet existing methods never bind a candidate's structural positions to image regions.} Each IDS operator carves a character into \textbf{slots}, the container positions its radicals fill, and a radical's appearance changes with the slot it occupies. For example, \glyphTian{} fills the entire right side of \glyphDian{} but only the right-bottom slot of \glyphZi{} (Figure~\ref{fig:intro_combined} (b)), so any representation blind to position is inherently ambiguous. This ambiguity surfaces as error when local evidence degrades: with no radical bound to a slot, blurring the right-top \glyphChuan{} of \glyphZi{} leaves only \glyphJin{} and \glyphTian{}, and the character drifts toward the visually similar \glyphDian{} (Figure~\ref{fig:intro_combined}(c)). Binding each radical to its slot instead reserves the right-top position for \glyphChuan{} and recovers \glyphZi{} (Figure~\ref{fig:intro_combined}(d)). Without this binding, radical transfer stays imprecise and look-alikes stay confusable, so the vast candidate space cannot be narrowed reliably.

\begin{figure}[t]
\centering
\includegraphics[width=\columnwidth,trim=420bp 218bp 366bp 227bp,clip]{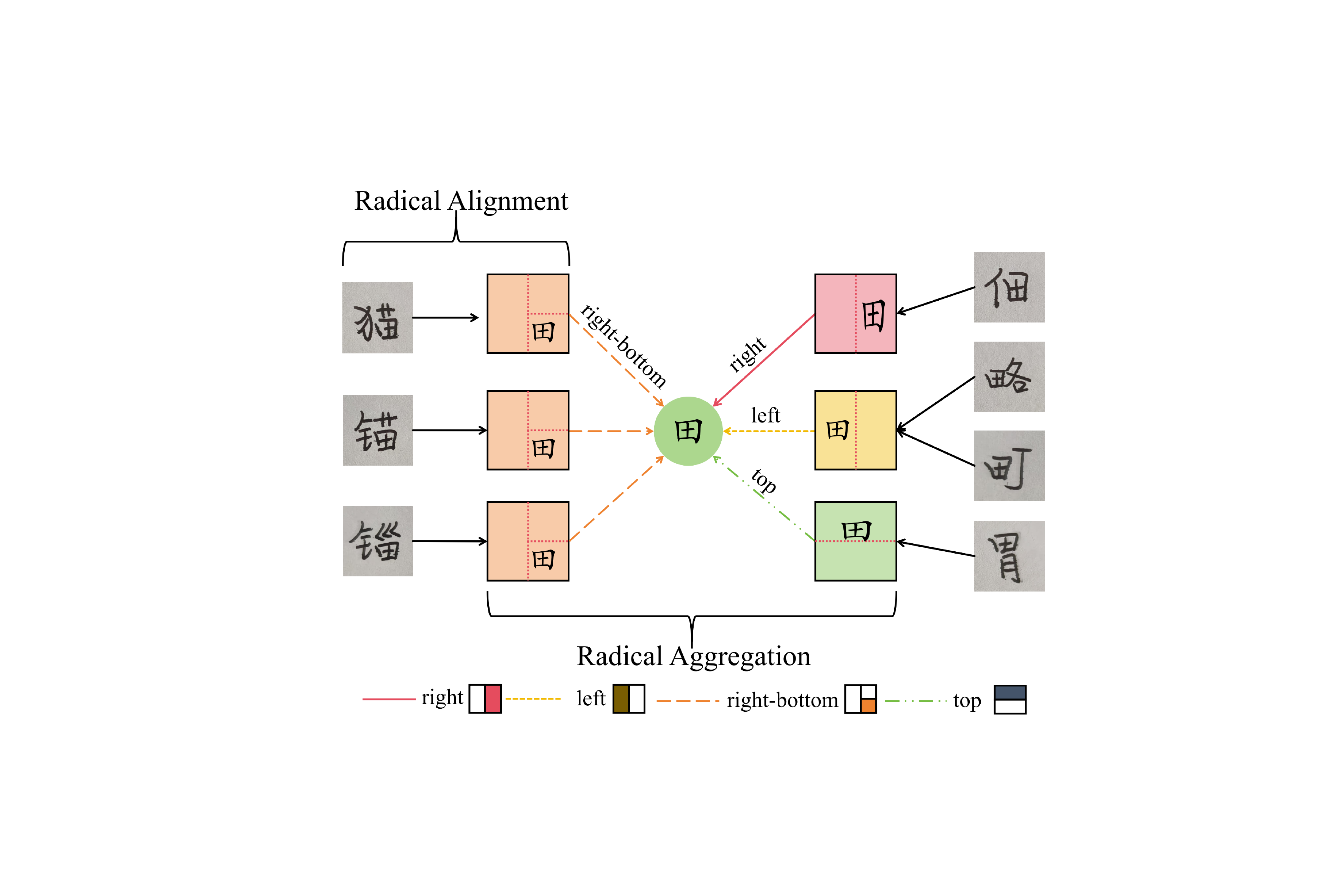}
\caption{Radical alignment (left) matches each IDS slot to its image region; aggregation (center) merges occurrences of \glyphTian{} across characters into one shared node, with typed edges recording their slots.}
\label{fig:rashared}
\end{figure}

\begin{figure}[t]
\centering
\includegraphics[width=\columnwidth]{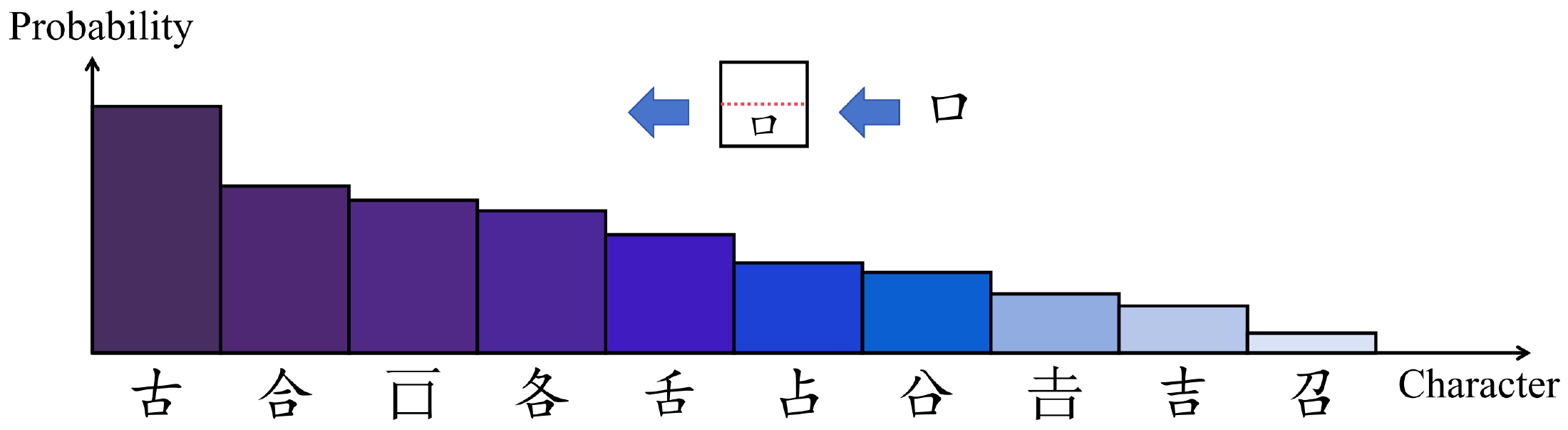}
\caption{Candidate distribution for a fixed radical and slot pair. Once \glyphKou{} is fixed at the given slot, its compositions occur with clearly different frequencies, which Disambiguate uses as a structural prior.}
\label{fig:rsr}
\end{figure}

Motivated by this, we propose \textbf{IDS-guided Align, Aggregate, and Disambiguate (IDS-AAD)}. Its central move is \textbf{Align}: binding each visual part to the structural slot it occupies (Figure~\ref{fig:rashared}, left), so a radical is never matched independently of where it sits. The other two components turn this binding into something usable at scale, addressing the two difficulties above. \textbf{Aggregate} answers data scarcity: since per-slot evidence is individually sparse, it merges recurring radicals across characters into one shared prototype while typed edges preserve slot information during message passing (Figure~\ref{fig:rashared}, center), so rare and unseen characters are described by radicals learned from common ones. \textbf{Disambiguate} answers the vast candidate space: it turns the bound slot evidence into label-free probabilities and, under a structural prior (Figure~\ref{fig:rsr}), rescores candidates on the slots where look-alikes differ.

To summarize, we make three contributions:
\begin{enumerate}
\item Prior radical-based methods model position either in the image or in the candidate's structural description, but none binds a candidate's IDS slots to image regions, so a candidate's radical is never checked against the region where its structure places it. We argue this gap underlies both difficulties of zero-shot CCR, learning rare characters and narrowing a vast candidate space.
\item We propose IDS-AAD, which closes this gap with three components. \emph{Align} binds each IDS slot to an image region derived from the IDS operators, with no pixel-level annotation. \emph{Aggregate} shares one prototype per radical across characters, so unseen characters inherit trained prototypes. \emph{Disambiguate} separates look-alikes by rescoring candidates on each slot's evidence. All three build on a base that keeps IDS structure as fixed typed edges rather than learned operator nodes.
\item IDS-AAD achieves the best accuracy at all five training scales on both handwritten and scene benchmarks, with average gains over GRSTR of 6.11 and 4.37 points, respectively. It also improves over its base at every severity of a controlled local-corruption study. Moreover, it brings consistent gains in practical rare-character (M5HisDoc) and line-OCR plug-in (PP-OCRv5) settings with low inference overhead.
\end{enumerate}

\section{Related Work}

\paragraph{Chinese Character Recognition.}
Zero-shot CCR labels a glyph from a candidate set that includes characters unseen during training. Because GB18030-2022 encodes 97,680 characters~\cite{MOE2022GB18030,CESI2024GB18030Amendment} with heavily long-tailed frequencies, a model that treats each character as an indivisible category has nothing to learn for the classes it never sees, so existing methods instead describe characters through radicals, following one of two routes: decomposing the image or decomposing the candidate structure. Beyond character-level classification, CCR is related to general scene-text and document recognition, where sequence-based and attention-based recognizers have been extensively studied~\cite{Baek2019STRComparison,Fang2021ABINet}.

\paragraph{Image-based decomposition methods.}
DenseRAN~\cite{Wang2018DenseRAN} and earlier radical analysis networks~\cite{Zhang2020RAN,Wang2019RadicalAggregation} read radicals off the glyph itself: spatial attention over a convolutional feature map decodes a caption of radicals interleaved with two-dimensional structure symbols. SD~\cite{Chen2021Stroke} lowers granularity to strokes and matches the decoded sequence against candidates, STAR~\cite{Zeng2023STAR} decodes strokes and radicals together, and CUE~\cite{Luo2023CUE} weights radicals by their self-information so informative ones count for more. A separate line extracts components geometrically, registering a glyph to reference shapes~\cite{Li2023StrokeExtraction}. These methods emit radicals one after another, so which region a decoded radical came from is never recorded. Attention can place a radical anywhere in the glyph, and once one radical is misread the rest of the sequence inherits the error. SideNet~\cite{Li2024SideNet} and JRED~\cite{Luo2025JRED} model radical positions via dense maps or sliding embeddings, yet neither binds candidate IDS parses to slot-specific image regions. \textbf{In contrast, our model fixes each radical's region before recognition: it partitions the feature map by the structural slots of the IDS and supervises every region against the radical the parse puts there.}

\paragraph{Structure-based decomposition methods.}
The other route keeps the image whole and works on the candidate side. HDE~\cite{Cao2020HDE} encodes a character's hierarchical decomposition into a fixed embedding, HierCode~\cite{Zhang2025HierCode} compresses that hierarchy into a binary codebook, and CCR-CLIP~\cite{Yu2023CCRCLIP} aligns images with linear IDS strings by contrastive retrieval~\cite{Radford2021CLIP}. Later work describes the structure in more detail, with formation trees~\cite{Hong2025FTCLIP}, direction-aware radical structure graphs~\cite{Dong2026GRSTR}, entropy-aware structural alignment~\cite{Luo2026EASA}, and learned latent components~\cite{Shi2025CoLa}, drawing on compositional graphs of Chinese characters more broadly~\cite{Wang2022CompositionalGraph,Pan2023CHGAT,Tao2019RadicalAware}. GRSTR~\cite{Dong2026GRSTR} encodes operators as learned nodes; CoLa~\cite{Shi2025CoLa} needs rendered candidate glyphs at test time. No matter how detailed the description becomes, it still meets the image as a single pooled vector, so no radical is tied to the place it should be visible and degradation anywhere in the glyph moves the whole comparison at once. \textbf{Instead, our method grounds the same description slot by slot, lets recurring radicals share one prototype while typed edges preserve slot information in forming character prototypes, and rescores candidates on the slots where they actually differ.}

\section{Method}

\paragraph{Problem Definition.}
Let $x$ be a character image and $\mathcal C$ the candidate vocabulary. In the zero-shot setting, some classes in $\mathcal C$ have no training images at all. Recognition is retrieval over $\mathcal C$:
\begin{equation}
\hat c=\arg\max_{c\in\mathcal C}S(x,c),
\label{eq:predict}
\end{equation}
where $S(x,c)$ scores how well $x$ matches candidate $c$. Zero-shot CCR requires $S$ to remain computable even when $c$ has no training image.

\paragraph{Overview.}

\begin{figure*}[t]
\centering
\includegraphics[width=0.98\textwidth]{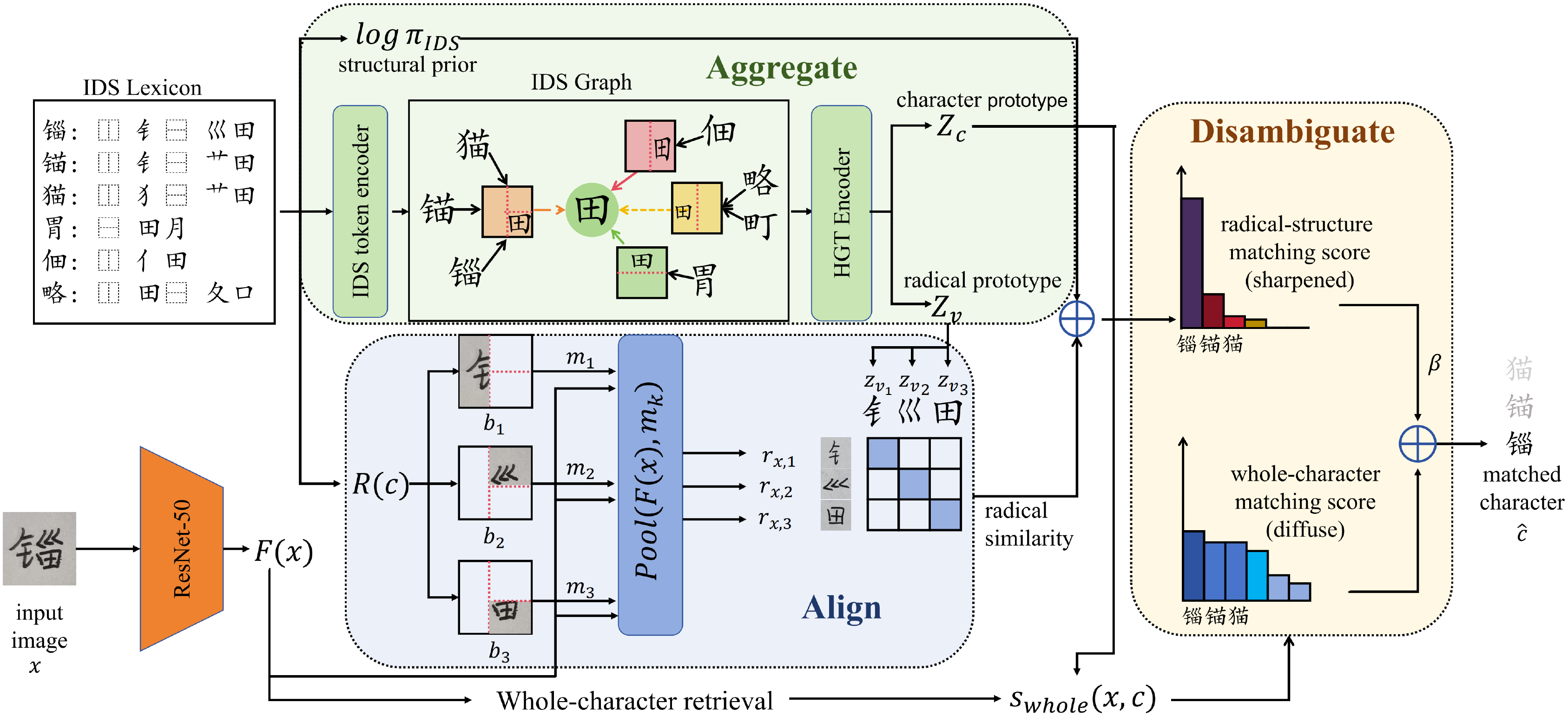}
\caption{Overview of IDS-AAD, with \glyphTian{} as the shared radical. Align turns the image feature $F(x)$ into one region feature $\mathbf r_{x,k}$ per IDS slot. Aggregate turns the IDS lexicon into the prototypes $\mathbf z_c$, $\mathbf z_v$ and the structural prior $\log\pi_{\rm IDS}$. Disambiguate takes both, together with the whole-character score $s_{\rm whole}$, and outputs $\hat c$.}
\label{fig:overview}
\end{figure*}

Figure~\ref{fig:overview} shows our model; we trace it on the input \glyphZi{}, whose radicals are \glyphJin{} on the left with \glyphChuan{} over \glyphTian{} on the right, encoded by a ResNet-50 into a feature map $F(x)$. \textbf{Aggregate} (Figure~\ref{fig:overview}, green part) encodes the IDS graph, in which every occurrence of a radical reaches one shared node, into character and radical prototypes $\mathbf z_c$, $\mathbf z_v$, so the prototype of \glyphTian{} draws on every character containing it. \textbf{Align} (Figure~\ref{fig:overview}, blue part) binds $F(x)$ to the IDS slots, pooling one region feature $\mathbf r_{x,k}$ for each of \glyphJin{}, \glyphChuan{}, and \glyphTian{} and training it against the prototype of the entity that slot holds. \textbf{Disambiguate} (orange part) scores each $\mathbf r_{x,k}$ against every entity in the lexicon inventory, couples the resulting slot similarity with the IDS structural prior $\log\pi_{\rm IDS}$, and combines it with the whole-character match $s_{\rm whole}$ into the score $S(x,c)$ that selects $\hat c$, here \glyphZi{}. Two ingredients come first: the IDS graph that Aggregate operates on, and the whole-character retrieval base that supplies $s_{\rm whole}$. Unlike GRSTR's learned operator nodes, we preserve IDS structure as fixed typed edges. We describe them first and then take the components in dependency order.

\paragraph{IDS graph construction.}

As the IDS lexicon and IDS graph at the left of the green block in Figure~\ref{fig:overview} show, we parse an IDS lexicon into a heterogeneous graph $\mathcal G$ whose character, atomic-component, and compositional-subtree nodes are each shared, so a node's representation reflects every character it occurs in. Every edge carries a relation type $r=(o,k,d)\in\mathcal T$, written from its IDS operator $o$, its child slot $k$, and its direction $d$, so each operator--slot pairing is its own relation and $\mathcal T$ is the relation set the graph encoder parameterizes. Training samples only seen-label subgraphs, so unseen character nodes get no gradient, while the full lexicon still supplies their prototypes at inference.

\paragraph{Whole-character retrieval base.}
As the bottom path from $F(x)$ to $s_{\rm whole}(x,c)$ in Figure~\ref{fig:overview} shows, whole-character retrieval matches the image against each candidate as one complete glyph, the same signal prior image--IDS retrieval methods use. A ResNet-50~\cite{He2016ResNet} encodes the image as a feature map $F(x)$; global average pooling (GAP) collapses $F(x)$ to one vector per channel, and a learned projection $W_v$ maps the result into the shared embedding space, giving the normalized image embedding $\mathbf v_x$. The score $s_{\rm whole}(x,c)$ is then the cosine similarity between $\mathbf v_x$ and $\mathbf z_c$, the prototype Aggregate reads off candidate $c$'s character node in $\mathcal G$, taken as given until then:
\begin{equation}
\mathbf v_x=\operatorname{norm}(W_v\operatorname{GAP}(F(x))),\quad
s_{\rm whole}(x,c)=\mathbf v_x^\top\mathbf z_c.
\end{equation}
The loss $\mathcal L_{\rm WCR}$ is a bidirectional contrastive objective at temperature $\tau$ between the image embeddings of a batch and the prototypes of the labels in it; images sharing a label count as positives in the prototype-to-image direction.

\subsection{Aggregate}

To let a radical's prototype draw on every character it occurs in, we merge every occurrence of a radical into one shared graph node and aggregate over its typed edges in two ways: aggregating the occurrences that fill the same slot, and aggregating those that fill different slots (Figure~\ref{fig:rashared}).

Attending over edges of the same type performs the first aggregation. All training characters that place a radical in the same slot of the same operator reach its node through one relation, so their images jointly inform that shared prototype and its relation-specific messages. Attending across edges of different type performs the second. In Figures~\ref{fig:rashared} and \ref{fig:overview}, \glyphTian{} reaches its shared node as a right-bottom, right, left, and top child, and each relation uses its own projection during message passing, preserving slot information when forming character prototypes $\mathbf z_c$. Reverse edges make the exchange bidirectional, so a subtree prototype also draws on the characters built from it. An unseen character therefore inherits trained prototypes for parts it never contributed an image to, which makes the per-slot comparisons of the next two components both meaningful.

Concretely, an IDS-token Transformer first encodes each node's serialized content in isolation, and a heterogeneous graph Transformer (HGT)~\cite{Hu2020HGT} then contextualizes every node by attending over $\mathcal G$ with a separate projection per relation $r\in\mathcal T$. Character nodes yield the retrieval prototypes $\mathbf z_c$, and component and subtree nodes the prototypes $\mathbf z_v$ (both $\ell_2$-normalized) that Align supervises and Disambiguate scores against. Aggregate learns one shared prototype $\mathbf z_v$ per component; slot-conditioning occurs via relation-specific HGT message passing over fixed IDS edges into $\mathbf z_c$.

\subsection{Align}

To make a radical's visual appearance and its structural prototype directly comparable at the same slot, we align each slot's image feature with the structural prototype of the entity occupying it: we derive one image region per IDS slot from the parse-tree operators, pool $F(x)$ over that region into a region feature $\mathbf r_{x,k}$, and match the result against the prototype $\mathbf z_{v_k}$ of the entity the label places there.

Starting from the normalized image box, each operator splits its box into one box per child, down to the depth we supervise. For \glyphZi{}, the outer left-right split gives a left box for \glyphJin{} and a right box for the \glyphChuan{}-over-\glyphTian{} subtree, which a further top-bottom split separates into \glyphChuan{} and \glyphTian{} (shown to depth two for illustration; all results use depth one, where the \glyphChuan{}-over-\glyphTian{} subtree is a single slot). This gives
\begin{equation}
\mathcal R(c)=\{(b_k,v_k)\}_{k=1}^{K_c},
\end{equation}
where $b_k$ is the image region assigned to slot $k$, $v_k$ is the entity (radical or subtree) the ground-truth label places there, and $K_c$ is the number of supervised slots of character $c$. Each region then reads its own evidence from the shared feature map through a binary mask $m_k(i,j)$ marking the pixels of $F(x)$ inside $b_k$:
\begin{equation}
\mathbf r_{x,k}=\operatorname{norm}\!\left(W_r \frac{\sum_{ij}m_k(i,j)F_{ij}(x)}{\sum_{ij}m_k(i,j)}\right).
\end{equation}
Here $F_{ij}(x)$ is the feature vector at location $(i,j)$ of $F(x)$, the sums perform masked average pooling over $b_k$, $W_r$ is a learned projection into the shared embedding space, and $\mathbf r_{x,k}$ is the resulting normalized region feature for slot $k$. Region features and prototypes enter the same objective at the same temperature $\tau$, pairing $\mathbf r_{x,k}$ with $\mathbf z_{v_k}$, which gives $\mathcal L_{\rm Align}$.

\subsection{Disambiguate}

To separate look-alike candidates that a whole-glyph match cannot tell apart, we ask of every candidate whether the image supports the radical it places in each of its slots, and gate its whole-character score by the answer. The per-slot similarities of Align are still taken against the prototype the ground-truth label assigns, which is unavailable at test time. We turn them into a label-free decision rule: for each slot we score its region against every entity the lexicon provides and normalize the scores into a softmax, so every candidate receives a probability that the entity it places in that slot is the one the image supports there.

Let $\mathcal V$ be the inventory of radical and subtree entities in the lexicon, $v_k^c$ the entity candidate $c$ places in its $k$-th slot, and $\mathbf r_{x,k}^c$ the region feature Align pools from $F(x)$ for that slot. At inference, both the slot region and entity are indexed by the candidate being scored, rather than fixed by the ground-truth label as during Align training. Then
\begin{equation}
p_k(v_k^c \mid x, c)=\frac{\exp((\mathbf r_{x,k}^c)^\top\mathbf z_{v_k^c}/\tau_p)}{\sum_{u\in\mathcal V}\exp((\mathbf r_{x,k}^c)^\top\mathbf z_u/\tau_p)}.
\end{equation}
Here $\mathbf z_{v_k^c}$ is the prototype of $v_k^c$, $\mathbf z_u$ ranges over all entities $u\in\mathcal V$, and $\tau_p$ is a fixed temperature. Normalizing over $\mathcal V$ gives label-free probabilities, though different candidate parses yield different slot regions and denominators. A candidate is convincing only if all of its slots are, so the gate takes the geometric mean of its slot probabilities, that is the average of their logarithms, and adds the smoothed IDS prior on the same log scale,
\begin{equation}
g(x,c)=\frac{1}{K_c}\sum_{k=1}^{K_c}\log p_k(v_k^c \mid x, c)+\omega\log\pi_{\rm IDS}(c).
\end{equation}
The average runs over the $K_c$ supervised slots of $c$, and $\pi_{\rm IDS}(c)$ is the additively smoothed frequency of the candidate's ordered child tuple among the lexicon entries that share its root operator, so it needs no training images. As Figure~\ref{fig:rsr} shows, it is far from uniform once a radical and slot are fixed. The weight $\omega$ brings the prior's log-frequency range onto the range of the slot log probabilities.

Assembling these pieces gives the full score,
\begin{equation}
S(x,c)=s_{\rm whole}(x,c)+\beta\,g(x,c),
\label{eq:score}
\end{equation}
which completes Eq.~\eqref{eq:predict}. The two terms carry different evidence: $s_{\rm whole}$ compares the image with a candidate as one complete glyph, while $g$, brought onto the similar scale as $s_{\rm whole}$ by the scale-calibration constant $\beta$, asks whether the entity the candidate places in each slot is supported by the image region of that slot. A candidate whose slots the image fails to support is therefore penalized even when its whole-character score is high, so look-alikes are separated on the slots where they actually differ.

\subsection{Training and Inference}

During training, we optimize the two contrastive losses over seen classes only, balanced by $\lambda$:
\begin{equation}
\mathcal L=\mathcal L_{\rm WCR}+\lambda\mathcal L_{\rm Align}.
\label{eq:loss}
\end{equation}
Disambiguate takes no part in training, since it adds no parameters and contributes no loss term.

At inference, we evaluate Eq.~\eqref{eq:predict} over the full vocabulary and score an unseen candidate through prototypes its radicals and subtrees inherit from seen characters. Extending the vocabulary needs new IDS entries, not images or retraining.

\section{Experiments}

\subsection{Experimental Settings}

\paragraph{Datasets.}
We evaluate on handwritten and scene-text benchmarks: \textbf{HWDB1.0--1.1} (2,678,424 images, 720 writers, 3,881 classes incl.\ 3,755 GB2312 Level-1 characters)~\cite{Liu2013HWDB}, \textbf{ICDAR2013} (224,419 images, 60 writers, same 3,755 classes)~\cite{Yin2013ICDAR}, and \textbf{CTW} (812,872 street-view images, 3,650 classes, with varied fonts, clutter, blur, and occlusion)~\cite{Yuan2018CTW}.

\paragraph{Evaluation metrics.}
Following prior character-recognition work, we use character accuracy, $\mathrm{Acc}=N_{\rm correct}/N_{\rm total}$, for both zero-shot protocols. Tables~\ref{tab:hw-main} and \ref{tab:ctw-main} report percentages and their mean over the five scales.

\subsection{Implementation Details}

Fixed hyperparameters: $\tau=\tau_p=0.07$, $\lambda=0.1$, $\omega=0.1$, $\beta=0.01$, supervision depth $1$. We train a from-scratch ResNet-50 encoder with Adam at batch size 128. The extended version gives the full configuration, explicit contrastive objective, operator region rules, grounding diagnostics, efficiency and application studies, why $\beta$ and $\omega$ are small, and sensitivity analyses (insensitive to $\beta,\omega$; stable for $\lambda\in[0.1,0.5]$).

\subsection{Baselines}

We compare against image-based and structure-based zero-shot baselines from Related Work:
\begin{itemize}
\setlength{\itemsep}{0pt}
\setlength{\parsep}{0pt}
\setlength{\topsep}{2pt}
\item \textbf{Image-based}: DenseRAN~\cite{Wang2018DenseRAN} (2D radical attention), SD~\cite{Chen2021Stroke} (stroke sequences), CUE~\cite{Luo2023CUE} (self-information weights), and STAR~\cite{Zeng2023STAR} (stroke--radical decoding).
\item \textbf{Structure-based}: HDE~\cite{Cao2020HDE} (hierarchical embeddings), CCR-CLIP~\cite{Yu2023CCRCLIP} (linear IDS retrieval), HierCode~\cite{Zhang2025HierCode} (binary codebook), FT-CLIP~\cite{Hong2025FTCLIP} (formation trees), GRSTR~\cite{Dong2026GRSTR} (directed radical-structure trees), and EASA~\cite{Luo2026EASA} (entropy-weighted alignment).
\end{itemize}
CCR-CLIP and GRSTR are reproduced ($\dagger$ in Tables~\ref{tab:hw-main}--\ref{tab:ctw-main}); others are quoted from their papers. SideNet, JRED, and CoLa are also re-implemented at HWDB $m=500$, where IDS-AAD leads all three (protocols and full comparisons in the extended version).

\subsection{Handwritten Character Recognition}

\paragraph{Setting.}
This protocol tests zero-shot recognition of handwritten characters, where the writing style is realistic but the target character has no training image at all. Following CCR-CLIP and GRSTR, we take the first $m\in\{500,1000,1500,2000,2755\}$ GB2312-ordered classes from HWDB1.0--1.1 for training and the last 1,000 classes from ICDAR2013 as the fixed unseen test set.

\begin{table}[t]
\centering
\small
\setlength{\tabcolsep}{1.3pt}
\begin{tabular}{@{}lrrrrrr@{}}
\toprule
& \multicolumn{5}{c}{$m$ for zero-shot training} & \\
\cmidrule(lr){2-6}
Method & $500$ & $1000$ & $1500$ & $2000$ & $2755$ & Avg. \\
\midrule
DenseRAN & 1.70 & 8.44 & 14.71 & 19.51 & 30.68 & 15.01 \\
HDE & 4.90 & 12.77 & 19.25 & 25.13 & 33.49 & 19.11 \\
SD & 5.60 & 13.85 & 22.88 & 25.73 & 37.91 & 21.19 \\
CUE & 7.43 & 15.75 & 24.01 & 27.04 & 40.55 & 22.96 \\
STAR & 7.54 & 19.47 & 27.79 & 35.53 & 43.86 & 26.84 \\
CCR-CLIP$^{\dagger}$ & 21.07 & 41.96 & 58.45 & 68.58 & 79.65 & 53.94 \\
HierCode & 6.22 & 20.71 & 35.39 & 45.67 & 56.21 & 32.84 \\
FT-CLIP & 26.17 & 50.68 & 62.25 & 70.39 & 78.96 & 57.69 \\
{GRSTR$^{\dagger}$} & {36.01} & {58.56} & {61.38} & {73.60} & {78.55} & {61.62} \\
EASA & 24.54 & 43.13 & 55.04 & 60.50 & 67.96 & 50.23 \\
SideNet$^{\dagger}$ & 11.01 & -- & -- & -- & -- & -- \\
JRED$^{\dagger}$ & 21.44 & -- & -- & -- & -- & -- \\
\midrule
IDS-AAD (Base) & 32.13 & -- & -- & -- & 84.69 & -- \\
\textbf{IDS-AAD} & \textbf{38.60} & \textbf{61.66} & \textbf{73.24} & \textbf{78.95} & \textbf{86.21} & \textbf{67.73} \\
\bottomrule
\end{tabular}
\caption{Character zero-shot accuracy (\%) on handwritten characters. Best is bold; $\dagger$: re-implemented; ``--'': not evaluated.}
\label{tab:hw-main}
\end{table}

\paragraph{Results.}
Table~\ref{tab:hw-main} shows accuracy at five training scales, where our method is best at every scale. The table separates methods along the two decomposition routes from Related Work. Structural encodings that never match against an explicit IDS parse, HDE's fixed embedding and HierCode's binary codebook, average 25.98\%, while CCR-CLIP$^{\dagger}$, FT-CLIP, {GRSTR$^{\dagger}$}, and EASA, which retrieve against an explicit IDS description, average {55.87\%}, more than double the four image-based baselines (15.01\% to 26.84\%, averaging 21.50\%). Ours reaches 67.73\%{, beating GRSTR$^{\dagger}$ (61.62\%) by 6.11 on average (2.59--11.86 across scales; 7.66 at $m=2755$).}

\subsection{Scene Character Recognition}

\paragraph{Setting.}
For CTW, the first 500 GB18030-ordered classes form the fixed unseen test set. The following $m\in\{500,1000,1500,2000,3150\}$ disjoint classes are used for training, so both splits come from the same scene-character dataset while sharing no character labels.

\begin{table}[t]
\centering
\small
\setlength{\tabcolsep}{1.3pt}
\begin{tabular}{@{}lrrrrrr@{}}
\toprule
& \multicolumn{5}{c}{$m$ for zero-shot training} & \\
\cmidrule(lr){2-6}
Method & $500$ & $1000$ & $1500$ & $2000$ & $3150$ & Avg. \\
\midrule
DenseRAN & 0.15 & 0.54 & 1.60 & 1.95 & 5.39 & 1.93 \\
HDE & 0.82 & 2.11 & 3.11 & 6.96 & 7.75 & 4.15 \\
SD & 1.54 & 2.54 & 4.32 & 6.82 & 8.61 & 4.77 \\
STAR & 1.19 & 3.77 & 8.04 & 11.00 & 11.27 & 7.05 \\
CCR-CLIP$^{\dagger}$ & 2.95 & 7.99 & 16.03 & 26.45 & 32.45 & 17.17 \\
HierCode & 1.67 & 2.59 & 4.54 & 7.02 & 9.13 & 4.99 \\
FT-CLIP & 2.56 & 9.17 & 15.69 & 24.36 & 32.39 & 16.83 \\
{GRSTR$^{\dagger}$} & {7.78} & {14.57} & {25.86} & {36.81} & {44.78} & {25.96} \\
\midrule
IDS-AAD (Base) & 6.94 & -- & -- & -- & 46.73 & -- \\
\textbf{IDS-AAD} & \textbf{8.43} & \textbf{22.96} & \textbf{29.33} & \textbf{40.83} & \textbf{50.09} & \textbf{30.33} \\
\bottomrule
\end{tabular}
\caption{Character zero-shot accuracy (\%) on scene characters. Best is bold; $\dagger$: re-implemented; ``--'': not evaluated.}
\label{tab:ctw-main}
\end{table}

\paragraph{Results.}
Table~\ref{tab:ctw-main} moves the same protocol to scene characters, where our method again outperforms every baseline at all five scales. The three tiers reappear, but scene noise erases the gap that separated two of them on handwriting: HDE and HierCode, the structural encodings without an explicit IDS match, average 4.57\%, essentially matching the three image-based baselines at 4.58\%. Only CCR-CLIP$^{\dagger}$, FT-CLIP, and {GRSTR$^{\dagger}$}, which retrieve against an explicit IDS parse, clear this floor, averaging {19.99\%}. Our method reaches 30.33\%{, beating GRSTR$^{\dagger}$ (25.96\%) by 4.37 on average (0.65--8.39 across scales; 5.31 at $m=3150$).}

\subsection{Ablation Studies}

Table~\ref{tab:ablation} reports the smallest and largest scales on the same whole-character base. The first two rows compare independent per-character IDS trees against the Shared IDS Heterogeneous Graph; the remaining rows isolate Align and Disambiguate. At the largest scales, Base exceeds GRSTR$^{\dagger}$ by 6.14/1.95 points (HWDB/CTW), which we attribute to fixed typed edges, and the three modules add 1.52/3.36. At $m = 500$, Base trails GRSTR$^{\dagger}$ by 3.88/0.84, so the modules' +6.47/+1.49 account for the entire lead.

\begin{table}[t]
\centering
\small
\setlength{\tabcolsep}{2.2pt}
\begin{tabular}{@{}cccrrrr@{}}
\toprule
& & & \multicolumn{2}{c}{HWDB} & \multicolumn{2}{c}{CTW} \\
\cmidrule(lr){4-5}\cmidrule(lr){6-7}
Aggregate & Align & Disambiguate & $500$ & $2755$ & $500$ & $3150$ \\
\midrule
& & & 32.13 & 84.69 & 6.94 & 46.73 \\
$\checkmark$ & & & 34.60 & 85.24 & 7.23 & 47.07 \\
$\checkmark$ & $\checkmark$ & & 36.20 & 85.87 & 8.04 & 49.11 \\
$\checkmark$ & & $\checkmark$ & 34.27 & 85.27 & 7.36 & 47.48 \\
$\checkmark$ & $\checkmark$ & $\checkmark$ & \textbf{38.60} & \textbf{86.21} & \textbf{8.43} & \textbf{50.09} \\
\bottomrule
\end{tabular}
\caption{Ablation accuracy (\%). Best results are bold.}
\label{tab:ablation}
\end{table}

\paragraph{Effect of aggregation.}
Switching from independent per-character IDS trees to the shared graph on the fixed base improves HWDB/CTW accuracy by 2.47/0.29 points at $m=500$ and 0.55/0.34 at the largest scales, with the largest gain where seen data is scarcest.

\paragraph{Effect of alignment.}
Adding Align on top of the shared graph improves HWDB/CTW accuracy by 1.60/0.81 points at $m=500$ and 0.63/2.04 at the largest scales. Unlike whole-character matching, Align supervises slot-to-region correspondence, yielding larger gains on cluttered scene text (CTW).

\paragraph{Interaction between alignment and disambiguation.}
To test whether Disambiguate works as a standalone rescorer, we run it with and without Align. Its gate $g(x,c)$ separates look-alike candidates only if $(\mathbf r_{x,k}^c)^\top\mathbf z_{v_k^c}$ really measures whether the region at slot $k$ supports the radical placed there. The masks come from the IDS parse alone, so region pooling runs either way, but only Align's loss trains $\mathbf r_{x,k}^c$ to carry slot-specific evidence rather than a generic crop. Without it, $p_k(v_k^c \mid x, c)$ has little to do with slot $k$, and Disambiguate barely moves accuracy: $-0.33/+0.13$ points at $m=500$ and $+0.04/+0.40$ at the largest scales for handwriting/scene. Once Align grounds $\mathbf r_{x,k}^c$ in its slot, the same gate yields $+2.40/+0.39$ and $+0.34/+0.98$, an order of magnitude larger and positive throughout. Thus, Disambiguate exploits slot-grounded regions supplied by Align, compounding rather than adding independently (prior controls and a reranking case in the extended version).

\paragraph{Grounding check.}
On 7,628 manually checked HWDB characters, 87.13\% of glyph pixel area falls in the rule slot (94.17\% left--right; 76.13\% hardest upper-left enclosure), and shifting slot boundaries by $\pm2.5\%$--$10\%$ gives an accuracy std of 0.05 (response-concentration analysis and visual maps in the extended version).

\subsection{Robustness to Local Corruption}

\begin{figure}[t]
\centering
\includegraphics[width=\columnwidth]{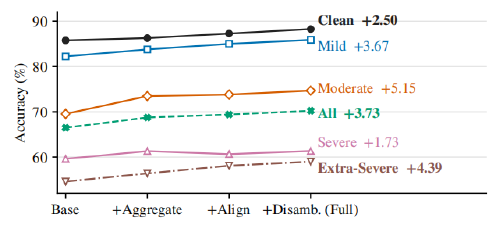}
\caption{Top-1 accuracy (\%) as the three contributions are added to the Base; labels at Full give the total change.}
\label{fig:local-corruption}
\end{figure}

Taking one ICDAR2013 test image per class from 400 unseen classes, we apply twelve deterministic corruptions (e.g., Gaussian blur, contrast fading, stains, ink occlusions) across fifteen regions (halves, thirds, quadrants, center), yielding 72,000 variants split at local-RMSE tertiles 0.069 and 0.119 into Mild, Moderate, and Severe (24,000 each). {Doubling their affected-region pixel residual and taking the top 24,000 by local RMSE ($\mathrm{RMSE}>0.202$) forms Extra-Severe; all 96,000 variants are pooled as All in Figure~\ref{fig:local-corruption}.}

Starting from Base, the full pipeline improves in every group, gaining 3.67, 5.15, 1.73, and 4.39 points from mild to extra-severe (+3.73 overall). Aggregation and same-checkpoint Disambiguate (with Align) stay positive throughout. Align improves mild and moderate variants but drops 0.67 points under severe corruption, yet Disambiguate recovers it ($+0.69$), keeping joint gains superadditive; on Extra-Severe, Align alone gains $+1.71$ and Full $+2.60$ over Aggregate ($+4.39$ over Base; per-tier breakdown and cases in the extended version).
\subsection{Practical Applicability and Efficiency}
Beyond isolated unseen splits, we evaluate IDS-AAD in three practical settings (protocols in the extended version): (1) expanding HWDB-2755 inference to the full 27,533-character IDS lexicon reaches 58.95\% (+10.67 points over GRSTR$^{\dagger}$); (2) on degraded historical rare characters (M5HisDoc~\cite{Shi2023M5HisDoc}, training frequency $<5$), it reaches 61.39\% vs.\ 54.30\% for GRSTR$^{\dagger}$; and (3) in a controlled line-level plug-in experiment re-recognizing PP-OCRv5's~\cite{Cui2025PaddleOCR3} low-confidence characters across 45,468 M5HisDoc text lines (official character boxes), it raises character accuracy from 71.68\% to 82.79\% (+11.11 points). On an RTX 4090, inference takes 0.2549\,ms/image with 1.10\,GB peak memory at 27,533 candidates (vs.\ 0.1601\,ms/image and 0.65\,GB for GRSTR$^{\dagger}$), linearly extrapolated to $\approx 3.90$\,GB at 97,680 characters.

\section{Conclusion}
We presented IDS-AAD for zero-shot Chinese character recognition, binding each visual part to its structural slot so radicals are matched and aggregated through where they sit. Aggregation shares radical evidence across characters, while disambiguation rescores look-alikes under a structural prior---letting unseen characters inherit trained prototypes and narrowing large candidate spaces.

Across handwritten, scene-character, historical rare-character, and line-OCR benchmarks, IDS-AAD improves zero-shot accuracy over prior methods with low inference overhead and stays robust under local corruption from mild to extra-severe. These results suggest that character structure helps most when tied to the right visible evidence, rather than encoded as one more global description. Our localization still relies on fixed positions; a natural next step is to adapt it to the actual shape of each glyph.

\bibliography{references}

\clearpage
\appendix
\twocolumn[
\begin{center}
{\LARGE\bfseries Supplementary Material\par}
\vspace{1.2em}
\end{center}
]

\section{Supplementary Overview}

This supplement gives the implementation detail and the diagnostic evidence that the main paper refers to but cannot fit. The sections answer four separate questions.

\emph{Can the results be reproduced?} \textbf{Reproducibility Details} fixes the splits, the model configuration, and the optimization settings behind \textsc{Implementation Details}. \textbf{IDS Region Construction} writes out, operator by operator, the deterministic region rule that \textsc{Align} states only in words. \textbf{Training and Inference Procedure} turns the two contrastive losses of \textsc{Training and Inference} into explicit formulas and describes how \textsc{Disambiguate} is evaluated in batches over the full candidate set.

\emph{Do the components work for the stated reason?} \textbf{Scale of the Score Constants $\beta$ and $\omega$} answers a natural objection to the final score: the two constants are numerically small, yet the gate they scale is not unimportant. \textbf{Extended Disambiguate Ablation} adds the case study and the controlled conditions the main paper's ablation has no room for, removing each half of the gate in turn to show that the improvement does not come from the structural prior alone{, together with hyperparameter sensitivity analyses ($\beta$, $\omega$, and $\lambda$)}.

\emph{Is the behavior visible in individual cases?} \textbf{Extended Align Grounding Analysis} gives the full statistics{, manual 7,628-character localization validation, boundary-shift sensitivity,} and five qualitative maps complementing the grounding check in the main paper. \textbf{Local Corruption Case Analysis} shows individual corrections underneath the aggregate curves of \textsc{Robustness to Local Corruption} {and reports an additional Extra-Severe split}.

{\emph{How does it compare, scale, and transfer to practical settings?} \textbf{Additional Re-implemented Baselines and Protocol Notes} reports partial-scale re-implemented comparisons (SideNet$^\dagger$, CoLa$^\dagger$, JRED$^\dagger$, and GRSTR$^\dagger$) and per-method configurations; \textbf{Runtime, Memory, and Scaling Analysis} details parameter counts, graph scale, training throughput, latency, and memory scaling up to 97,680 candidates; and \textbf{Full-Lexicon Retrieval and Practical Applicability} evaluates full 27,533-character retrieval, historical rare characters (M5HisDoc), and controlled line-OCR plug-in re-recognition (PP-OCRv5).} \textbf{Future Work} states the main limitation left by the fixed slot geometry and how we plan to remove it.

\section{Reproducibility Details}

This section makes the main paper's \textsc{Implementation Details} paragraph executable: everything below is what a reimplementation would need and the main paper compresses into one paragraph.

\subsection{Data and Evaluation Protocols}

This subsection fixes the class splits and unseen candidate vocabulary of the two zero-shot protocols, then describes the structural lexicon from which the IDS graph is built.

For handwritten recognition, HWDB1.0--1.1 supplies the first $m\in\{500,1000,1500,2000,2755\}$ GB2312-ordered classes for training, and the last 1,000 classes of ICDAR2013 form a fixed unseen test vocabulary. For scene-text recognition, the first 500 GB18030-ordered CTW classes form the fixed unseen test vocabulary, and the following $m\in\{500,1000,1500,2000,3150\}$ disjoint classes supply training images. In both protocols, accuracy is computed only over the fixed unseen candidate vocabulary, and no test class contributes a complete-character training image.

The structural lexicon enters training only as label-free side information, never as a label and never as a path to an unseen class. It is the 27,533-entry IDS resource released with CCR-CLIP, whose twelve Unicode composition operators we parse with fixed slot orders{; this lexicon fixes one canonical decomposition per character, so each character corresponds to a unique IDS graph}. Parsing and aggregating repeated entities produces 27,533 character nodes, 115 atomic-component nodes, 28,342 compositional-subtree nodes, and 415,360 directed edges including reverse relations. During training, message-passing subgraphs are rooted only at seen labels and follow outgoing position edges, so unseen character nodes never enter a training subgraph. The complete lexicon is used only to construct candidate prototypes at inference.

\subsection{Model and Optimization Configuration}

\begin{table*}[t]
\centering
\small
\setlength{\tabcolsep}{5pt}
\begin{tabular}{@{}lll@{}}
\toprule
Component & Setting & Value \\
\midrule
Visual encoder & Backbone & ResNet-50 trained from scratch \\
Visual input & Preprocessing & Resize to $32\times32$, bilinear upsampling to $128\times128$ \\
IDS token encoder & Initialization & Random; no pretrained weights \\
IDS token encoder & Transformer & 2 layers, width 512, 8 attention heads \\
Shared graph encoder & HGT & 2 layers, width 512, 4 attention heads \\
Optimization & Optimizer & Adam, $(\beta_1,\beta_2)=(0.9,0.98)$, no weight decay \\
Optimization & Batch size / epochs & 128 / 5 \\
Optimization & Learning rates & $10^{-4}$ (vision and HGT), $3\times10^{-5}$ (text) \\
Whole-character retrieval & Contrastive temperature ($\mathcal L_{\rm WCR}$ and $\mathcal L_{\rm Align}$) & $\tau=0.07$ \\
Align & Supervision depth / cached-region cap & 1 / 8 \\
Align & Region feature layer & ResNet layer3 (HWDB), layer4 (CTW) \\
Align & Loss weight & $\lambda=0.1$ \\
Align & Enclosure inner inset ratio & $0.18$ \\
Disambiguate & Slot temperature & $\tau_p=0.07$ \\
Disambiguate & Scale constants & $\beta=0.01$ / $\omega=0.1$ \\
Disambiguate & Prior smoothing & $\alpha=0.05$ \\
\bottomrule
\end{tabular}
\caption{Configuration used for all IDS-AAD results in the main paper.}
\label{tab:app-config}
\end{table*}

Table~\ref{tab:app-config} collects every architectural and optimization constant behind the reported numbers; the model is implemented in PyTorch. Two things the table cannot express follow it: the meaning of the supervision depth, and the run pipeline shared by all results.

The one entry that needs explanation is the supervision depth. The region builder recurses to a configurable depth: depth one supervises the immediate children of the root, depth two additionally splits each structured child into its own slots, and so on. All reported results use depth one, which yields two or three targets per structured character and keeps each target tied to a single coarse layout.

The ablated variants differ from each other in exactly one place each, and never in the whole-character contrastive objective. The two Aggregate settings differ only in whether recurring components are stored as independent per-character IDS trees or aggregated into the Shared IDS Heterogeneous Graph. Align adds root-slot contrastive supervision on top. Disambiguate changes only inference-time scoring, on a fixed Align checkpoint.

All runs share one pipeline and one fixed random seed, so a reported number depends on nothing but the settings above. The Shared IDS Heterogeneous Graph is built over the union of training and evaluation characters. The visual encoder, graph encoder, IDS token encoder, and region projection are then trained jointly from scratch for 5 epochs. Candidate prototypes, depth-one slot regions, and shared component prototypes are exported for the zero-shot evaluation vocabulary, and every test image is scored against the complete candidate set. The environment is Python 3.12, PyTorch 2.8 with CUDA 12.8 and PyTorch Geometric 2.7, on a single RTX 4090.

\section{IDS Region Construction}

This section specifies the map from an IDS operator to the region $b_k$ of every slot $k$, completely and in closed form (Table~\ref{tab:app-regions}). The main paper's \textsc{Align} subsection states the principle, that each operator splits its box into one box per child, but illustrates only the left--right and top--bottom cases; the remaining ten rules are given here. The rules are fixed constants, never learned and identical across datasets and training scales, which is what lets Align supervise slots with neither radical boxes nor pixel masks. Let the box being split be $B=[x_1,y_1,x_2,y_2]$, with width $w=x_2-x_1$ and height $h=y_2-y_1$.

\begin{table*}[t]
\centering
\small
\setlength{\tabcolsep}{2.0pt}
\begin{tabular}{@{}lll@{}}
\toprule
Layout & First child box & Remaining child box(es) \\
\midrule
Left--right & $[x_1,y_1,x_1+.5w,y_2]$ & $[x_1+.5w,y_1,x_2,y_2]$ \\
Top--bottom & $[x_1,y_1,x_2,y_1+.5h]$ & $[x_1,y_1+.5h,x_2,y_2]$ \\
Left--middle--right & $[x_1,y_1,x_1+w/3,y_2]$ & $[x_1+w/3,y_1,x_1+2w/3,y_2]$; $[x_1+2w/3,y_1,x_2,y_2]$ \\
Top--middle--bottom & $[x_1,y_1,x_2,y_1+h/3]$ & $[x_1,y_1+h/3,x_2,y_1+2h/3]$; $[x_1,y_1+2h/3,x_2,y_2]$ \\
Full enclosure & $B$ (outer) & $\operatorname{inset}_{.18}(B)$ \\
Open bottom & $[x_1,y_1,x_2,y_1+.6h]$ (outer) & $[x_1+.12w,y_1+.35h,x_2-.12w,y_2]$ \\
Open top & $[x_1,y_1+.4h,x_2,y_2]$ (outer) & $[x_1+.12w,y_1,x_2-.12w,y_1+.65h]$ \\
Open right & $[x_1,y_1,x_1+.6w,y_2]$ (outer) & $[x_1+.35w,y_1+.12h,x_2,y_2-.12h]$ \\
Upper-left enclosure & $[x_1,y_1,x_1+.65w,y_1+.65h]$ (outer) & $[x_1+.28w,y_1+.28h,x_2,y_2]$ \\
Upper-right enclosure & $[x_1+.35w,y_1,x_2,y_1+.65h]$ (outer) & $[x_1,y_1+.28h,x_2-.28w,y_2]$ \\
Lower-left enclosure & $[x_1,y_1+.35h,x_1+.65w,y_2]$ (outer) & $[x_1+.28w,y_1,x_2,y_2-.28h]$ \\
Overlap & $B$ & $B$ \\
\bottomrule
\end{tabular}
\caption{Normalized child boxes for the twelve IDS operators. Coordinates are written as $[x_1,y_1,x_2,y_2]$ relative to the box being split. For enclosure operators, ``outer'' denotes the listed first box after subtracting the second box.}
\label{tab:app-regions}
\end{table*}

\begin{figure*}[t]
\centering
\includegraphics[width=0.94\textwidth]{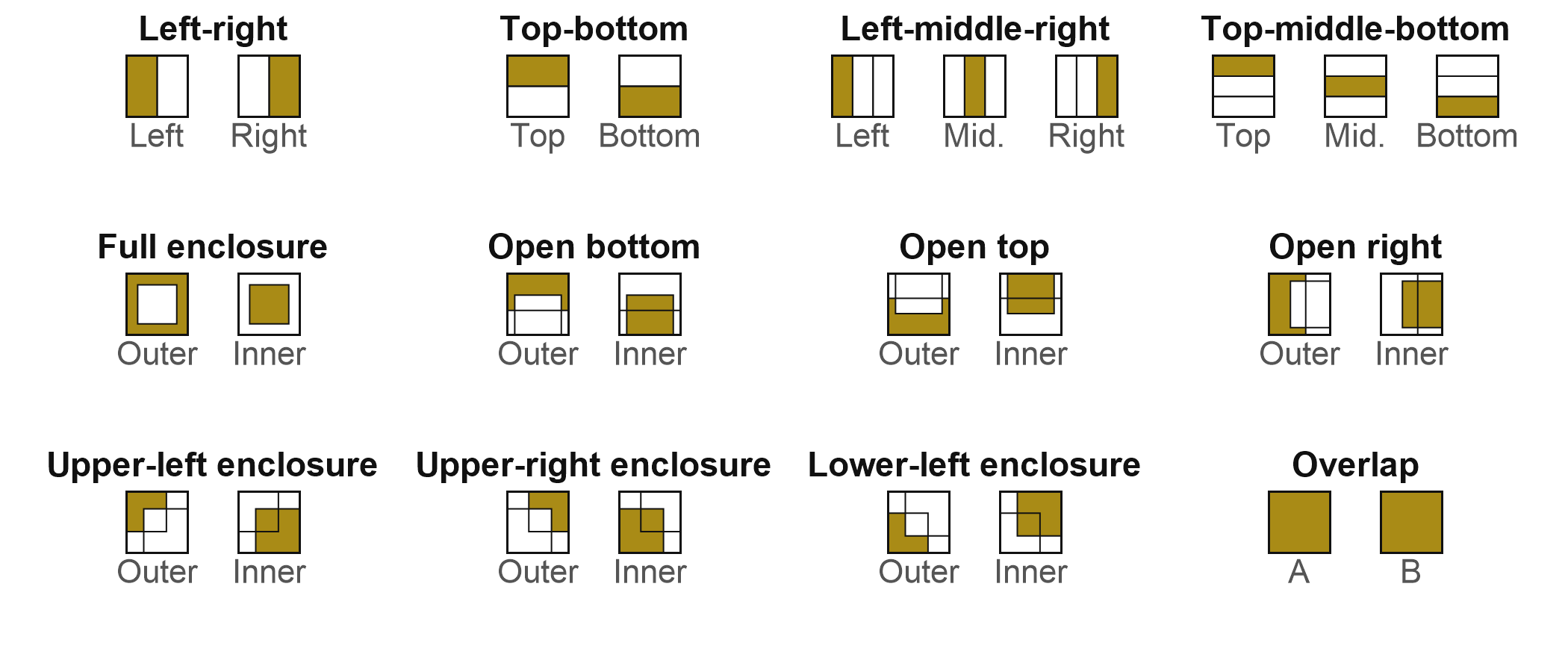}
\caption{Visual index of the 26 ordered slots induced by the twelve IDS layouts. Each miniature box highlights one slot mask in gold; white denotes regions excluded from that slot. For enclosure layouts, Outer is the first child box after subtracting Inner. The two Overlap slots are ordered separately although both use the complete box.}
\label{fig:app-slot-layouts}
\end{figure*}

Figure~\ref{fig:app-slot-layouts} pairs the coordinates in Table~\ref{tab:app-regions} with one visual token per operator--slot relation. Given a feature map $F(x)$, each normalized box is rasterized at the feature-map resolution, and a region feature is the masked average of spatial features followed by a learned projection and $\ell_2$ normalization. Where an exclusion box is present, its rasterized cells are dropped before averaging. The construction ties each supervised child to one operator slot, and the learned projection and shared graph prototype then decide which visual patterns matter inside that coarse region.

\section{Training and Inference Procedure}

This section makes two things explicit that the main paper's \textsc{Training and Inference} subsection states only in words: the form of the two contrastive losses, described there as ``a bidirectional contrastive objective at temperature $\tau$'', and the way the gate is actually computed over the full candidate set.

\subsection{Joint Whole-Character and Root-Slot Training}

Both losses are written out here, along with the single forward pass that supplies the embeddings on both sides of the pairing.

For each minibatch, the visual encoder computes one shared feature map per image, from which global average pooling yields the whole-character embedding. In parallel, the ground-truth character's parsed root supplies two or three $(\text{box},\text{target node})$ pairs, and masked pooling over those boxes gives the region embeddings. On the other side, the graph encoder emits the ground-truth character prototype together with the shared component or subtree prototypes. Whole-character embeddings and character prototypes are trained with the bidirectional contrastive objective $\mathcal L_{\rm WCR}$; region embeddings and root-child prototypes use the same form for $\mathcal L_{\rm Align}$. Written out, let $\mathcal B$ be the items of one side of the pairing (images for $\mathcal L_{\rm WCR}$, supervised regions for $\mathcal L_{\rm Align}$), $\mathbf a_i$ the normalized embedding of item $i$, $\mathcal P$ the distinct targets present in the batch, $\mathbf b_j$ the normalized prototype of target $j\in\mathcal P$, $y_i$ the target of item $i$, and $\mathcal B_j=\{i:y_i=j\}$. With temperature $\tau$,

\begin{align}
\mathcal L_{\rm i2t}&=-\frac{1}{|\mathcal B|}\sum_{i\in\mathcal B}
\log\frac{\exp(\mathbf a_i^\top\mathbf b_{y_i}/\tau)}
{\sum_{j\in\mathcal P}\exp(\mathbf a_i^\top\mathbf b_j/\tau)},\\
\mathcal L_{\rm t2i}&=-\frac{1}{|\mathcal P|}\sum_{j\in\mathcal P}\frac{1}{|\mathcal B_j|}
\sum_{i\in\mathcal B_j}\log\frac{\exp(\mathbf a_i^\top\mathbf b_j/\tau)}
{\sum_{i'\in\mathcal B}\exp(\mathbf a_{i'}^\top\mathbf b_j/\tau)},\\
\mathcal L_{\bullet}&=\tfrac12(\mathcal L_{\rm i2t}+\mathcal L_{\rm t2i}).
\end{align}
The inner average over $\mathcal B_j$ makes every image of a label a positive in the prototype-to-item direction, while the item-to-prototype direction keeps one target per item. The combined objective is
\begin{equation}
\mathcal L=\mathcal L_{\rm WCR}+0.1\mathcal L_{\rm Align}.
\end{equation}
Because repeated root children map to the same graph node, all their region observations update one shared prototype.

\subsection{Batched Disambiguate Scoring}

This subsection shows how the gate is evaluated against the entire candidate set without a separate forward pass per candidate, and gives the exact form of the score and its prior.

At inference, the complete candidate vocabulary is grouped by root operator. Within each operator, an index maps every slot to the component or subtree prototype each candidate places there, so Align pools the required root regions once per image and operator. Slot similarities are temperature-scaled and normalized over the whole lexicon inventory $\mathcal V$, {yielding label-free per-slot probabilities; because different candidate parses can induce different operator--slot regions, they may yield different softmax denominators, while the full-$\mathcal V$ softmax runs only once per operator--slot region per image.} For candidate $c$, Disambiguate averages the resulting log probabilities across its $K_c$ slots (with slot entity $v_k^c$ and candidate-specific slot region feature $\mathbf r_{x,k}^c$) and adds the smoothed IDS prior:
\begin{align}
g(x,c)&=\frac{1}{K_c}\sum_{k=1}^{K_c}\log p_k(v_k^c \mid x, c)+0.1\log\pi_{\rm IDS}(c),\label{eq:app-gate}\\
S(x,c)&=s_{\rm whole}(x,c)+0.01g(x,c).\label{eq:app-score}
\end{align}
For root operator $o_c$ and ordered child tuple $\mathbf u_c$, the prior is
\begin{equation}
\pi_{\rm IDS}(c)=\frac{n(o_c,\mathbf u_c)+\alpha}{N(o_c)+\alpha(|\mathcal S_{o_c}|+1)},
\end{equation}
where $n(o_c,\mathbf u_c)$ counts lexicon entries with exactly that operator and child tuple, $N(o_c)$ counts all entries with that operator, and $\mathcal S_{o_c}$ is the set of distinct tuples observed for it. Counts are taken once over the 27,533-entry lexicon with additive smoothing $\alpha=0.05$. Candidate prototypes, operator-group indices, part matrices, and prior values are cached on the GPU; root pooling and slot softmax operations are evaluated in batches.

\section{Scale of the Score Constants $\beta$ and $\omega$}

The main paper lists $\beta=0.01$ and $\omega=0.1$ among its fixed constants and says they bring the gate onto the scale of $s_{\rm whole}$. This section justifies that sentence, because the values invite the opposite reading: a gate multiplied by $0.01$ can hardly matter, in which case the Disambiguate ablation would be hard to explain. The two orders of magnitude follow from the units of the quantities added in Eqs.~\eqref{eq:app-gate} and \eqref{eq:app-score}, not from any judgment about how much the radical evidence matters.

\begin{figure}[t]
\centering
\includegraphics[width=\columnwidth]{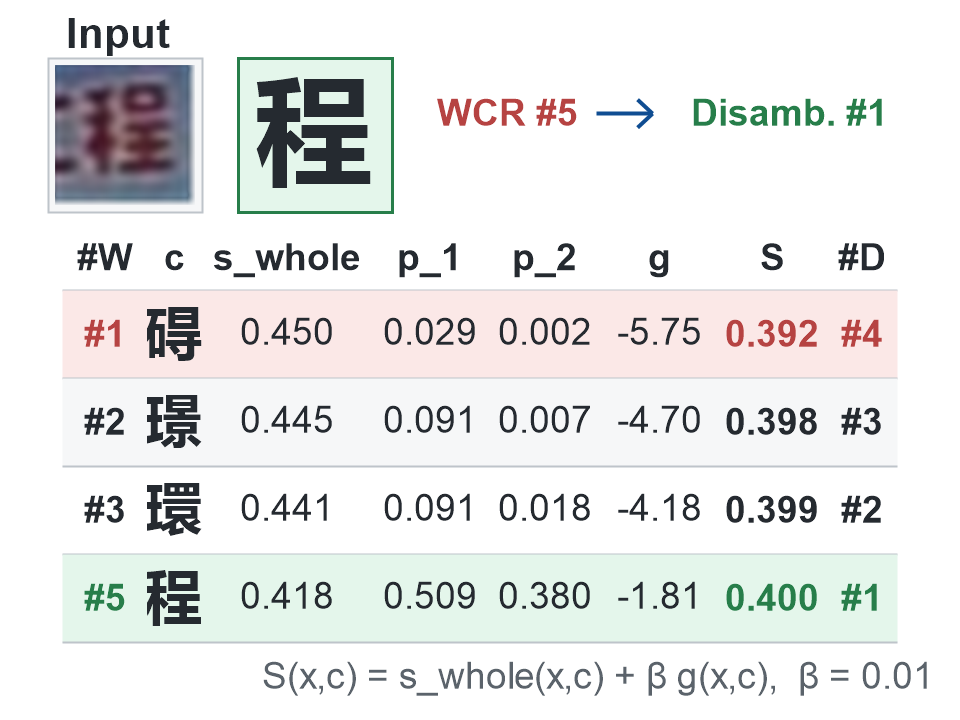}
\caption{A same-checkpoint Disambiguate correction on CTW. The table shows the WCR top three and target U+7A0B using the notation of Eqs.~\eqref{eq:app-gate}--\eqref{eq:app-score}. Adding the gate moves the target from rank 5 to rank 1 among 500 candidates.}
\label{fig:app-disambiguation-case}
\end{figure}

The whole-character term $s_{\rm whole}=\mathbf v_x^\top\mathbf z_c$ is a cosine similarity between $\ell_2$-normalized vectors, so it lies in $[-1,1]$ and separates close candidates by a few hundredths. The gate $g$ is built from log probabilities instead. Each $\log p_k$ is normalized over the full lexicon entity inventory $\mathcal V$ (tens of thousands of atomic components and compositional subtrees). Even when an image strongly supports a slot's entity, temperature-scaled normalization over this large inventory spreads probability mass across visually or structurally related entities, so slot log probabilities typically span roughly $-1$ to $-10$ (for example, in Figure~\ref{fig:app-disambiguation-case}, the target's slot log probabilities are $\log 0.509\approx -0.68$ and $\log 0.380\approx -0.97$, whereas a mismatched candidate drops to $\log 0.002\approx -6.21$). The prior adds a second log-scale term whose range comes from lexicon frequencies rather than the image. Added raw, $g$ would swamp $s_{\rm whole}$ by two orders of magnitude and the final score would ignore the whole-character evidence.

Both constants therefore convert a log-scale quantity onto the bounded similarity scale of the final score: $\omega$ brings the prior's log-frequency range onto that of the slot log probabilities, and $\beta$ brings the combined gate onto that of $s_{\rm whole}$. A small numerical value is what such a conversion requires and says nothing about the size of the effect. The ablations bear this out: removing the components these constants scale changes accuracy by up to several points, far more than their magnitudes would suggest if they were importance weights.

\section{Extended Disambiguate Ablation}

The main paper's ablation shows that Disambiguate helps only once Align is present, and refers here for a reranking case and prior controls. This section supplies that case and answers the question the ablation leaves open. The gate mixes image-conditioned slot probabilities with the IDS structural prior, and the prior needs no image at all, so if it alone accounted for the improvement the main paper's conclusion would not follow. We first trace one reranking decision candidate by candidate, then remove each half of the gate in turn on fixed checkpoints, retraining nothing.

\subsection{A Reranking Case Traced Candidate by Candidate}

One correction is traced end to end here, from the whole-character score gap through the slot probabilities to the reversed final ranking.

Figure~\ref{fig:app-disambiguation-case} exposes the decision behind one same-checkpoint reranking success. Whole-character retrieval scores the target U+7A0B $0.0312$ below its top-1 U+788D. For the target, the first and second root-slot probabilities are $0.509$ and $0.380$; for the wrong top-1 they are only $0.029$ and $0.002$, with the incompatible second subtree providing the strongest contradiction. The four displayed candidates share the same weighted prior term, $\omega\log\pi_{\rm IDS}(c)=-0.9858$, so their gate difference comes from image-conditioned slot evidence alone. As a result, $g(x,c)$ is $-1.81$ for the target against $-5.75$ for the wrong top-1, which reverses their final scores to $0.400$ and $0.392$.

\subsection{Controlled Ablation of the IDS Structural Prior}

This subsection defines the two inference-only controls that separate the gate's image-conditioned term from its structural-prior term, and reports what each contributes.

The Disambiguate score above combines image-conditioned slot evidence with the IDS structural prior $\pi_{\rm IDS}$. We isolate the two terms with complementary inference-only controls: the no-prior condition sets $\omega=0$, and the prior-only condition retains $\omega=0.1$ but zeroes the slot-evidence coefficient. Each control reuses the checkpoint, whole-character and radical prototypes, part cache, candidate vocabulary, and all other applicable inference settings from the corresponding main-paper run. We report all-candidate Disambiguate for both Shared and Shared+Align checkpoints.

\begin{table}[t]
\centering
\small
\setlength{\tabcolsep}{2.0pt}
\begin{tabular}{@{}rcrrrr@{}}
\toprule
$m$ & Ckpt. & WCR & Full & $\omega=0$ & Prior \\
\midrule
\multicolumn{6}{c}{HWDB} \\
500  & Shared       & 34.60 & 34.27 & 34.36 & 34.58 \\
500  & Shared+Align & 36.20 & 38.60 & 38.58 & 36.22 \\
2755 & Shared       & 85.24 & 85.27 & 85.27 & 85.25 \\
2755 & Shared+Align & 85.87 & 86.21 & 86.19 & 85.88 \\
\midrule
\multicolumn{6}{c}{CTW} \\
500  & Shared       &  7.23 &  7.36 &  7.41 &  7.21 \\
500  & Shared+Align &  8.04 &  8.43 &  8.35 &  8.04 \\
3150 & Shared       & 47.07 & 47.48 & 47.49 & 47.17 \\
3150 & Shared+Align & 49.11 & 50.09 & 49.90 & 49.36 \\
\bottomrule
\end{tabular}
\caption{Inference-only controls on fixed checkpoints (accuracy \%). WCR is whole-character retrieval alone, Full uses the complete score over all candidates, $\omega=0$ removes the prior, and Prior keeps $\omega=0.1$ while zeroing slot evidence. No model is retrained.}
\label{tab:app-disambiguate-prior}
\end{table}

Table~\ref{tab:app-disambiguate-prior} shows that the structural prior has little effect at the handwriting endpoints and a modest effect on the aligned CTW checkpoints. The prior-only score stays close to WCR: on the Shared+Align checkpoints it moves accuracy by only $+0.02$, $+0.01$, $+0.00$, and $+0.25$ points for HWDB-500, HWDB-2755, CTW-500, and CTW-3150. Restoring image-conditioned slot evidence raises those prior-only results by $+2.38$, $+0.33$, $+0.39$, and $+0.73$ points. The full-model improvement therefore cannot be attributed to the nonuniform IDS structural prior alone; the visually grounded slot probabilities contribute independently.

\subsection{{Hyperparameter Sensitivity ($\beta$, $\omega$, and $\lambda$)}}

{We further verify that IDS-AAD is insensitive to its fixed hyperparameters and that the structural prior does not filter out rare compositions. Across all 8 settings in Table~\ref{tab:app-disambiguate-prior}, setting $\omega=0$ shifts accuracy by at most $0.19$ percentage points, and on CTW-3150 Disambiguate with $\omega=0$ still adds $+0.79$ points over Aggregate+Align ($49.90\%$ vs.\ $49.11\%$). Varying $\beta\in[0.005, 0.015]$ produces an accuracy standard deviation of only $0.14$, and varying $\omega\in[0.05, 0.15]$ produces a standard deviation of $0.004$. Because additive smoothing ($\alpha=0.05$) keeps rare structural tuples strictly nonzero and the gate re-scores rather than eliminates candidates, rare compositions remain retrievable.}

{For the training loss balance $\lambda$ in the joint training objective of the main paper, a sweep over $\lambda\in\{0, 0.1, \dots, 1.0\}$ on CTW-3150 (single seed) shows stable gains across $\lambda\in[0.1, 0.5]$, achieving $49.28\%$--$50.09\%$ (default $\lambda=0.1$) versus $47.48\%$ without Align ($\lambda=0$), and declining only when the auxiliary loss dominates at $\lambda\ge 0.9$ ($47.26\%$ and $46.11\%$).}

\section{Extended Align Grounding Analysis}

This section complements the main paper's grounding check with response-concentration diagnostics (definition, evaluated population, confidence intervals, and paired test), five qualitative similarity maps, manual validation against real radical boundaries, and boundary-shift sensitivity.

\begin{figure}[t]
\centering
\begingroup
\setlength{\tabcolsep}{1pt}
\begin{tabular}{@{}cccccc@{}}
\multicolumn{2}{c}{(a) Left--right} & \multicolumn{2}{c}{(b) Left--right} & \multicolumn{2}{c}{(c) Top--bottom} \\
Left & Right & Left & Right & Top & Bottom \\[-1pt]
\includegraphics[width=0.125\columnwidth,trim=7bp 175bp 446bp 33bp,clip]{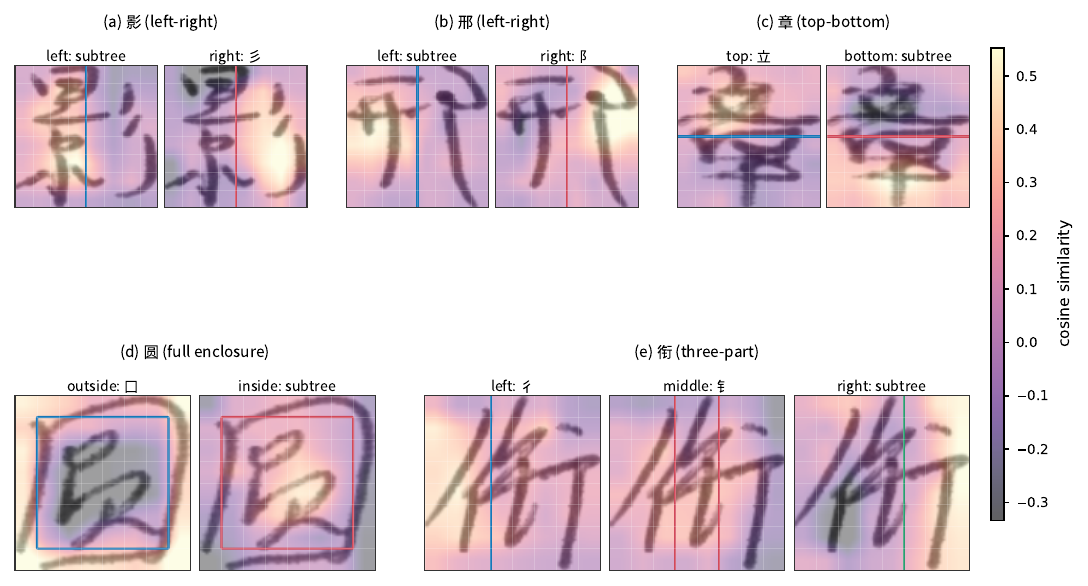} &
\includegraphics[width=0.125\columnwidth,trim=79bp 175bp 374bp 33bp,clip]{Figures/ra_grounding_examples_appendix.pdf} &
\includegraphics[width=0.125\columnwidth,trim=167bp 175bp 285bp 33bp,clip]{Figures/ra_grounding_examples_appendix.pdf} &
\includegraphics[width=0.125\columnwidth,trim=239bp 175bp 213bp 33bp,clip]{Figures/ra_grounding_examples_appendix.pdf} &
\includegraphics[width=0.125\columnwidth,trim=327bp 175bp 125bp 33bp,clip]{Figures/ra_grounding_examples_appendix.pdf} &
\includegraphics[width=0.125\columnwidth,trim=400bp 175bp 52bp 33bp,clip]{Figures/ra_grounding_examples_appendix.pdf} \\[2pt]
\multicolumn{2}{c}{(d) Full enclosure} & \multicolumn{3}{c}{(e) Left--middle--right} & \\
Outside & Inside & Left & Middle & Right & \\[-1pt]
\includegraphics[width=0.125\columnwidth,trim=7bp 0bp 430bp 200bp,clip]{Figures/ra_grounding_examples_appendix.pdf} &
\includegraphics[width=0.125\columnwidth,trim=96bp 0bp 341bp 200bp,clip]{Figures/ra_grounding_examples_appendix.pdf} &
\includegraphics[width=0.125\columnwidth,trim=205bp 0bp 232bp 200bp,clip]{Figures/ra_grounding_examples_appendix.pdf} &
\includegraphics[width=0.125\columnwidth,trim=294bp 0bp 143bp 200bp,clip]{Figures/ra_grounding_examples_appendix.pdf} &
\includegraphics[width=0.125\columnwidth,trim=383bp 0bp 54bp 200bp,clip]{Figures/ra_grounding_examples_appendix.pdf} & \\
\end{tabular}\\[-1pt]
Cosine similarity: lower\;\raisebox{1.1ex}[0pt][0pt]{\rotatebox{-90}{\includegraphics[height=0.18\columnwidth,trim=478bp 17bp 36bp 24bp,clip]{Figures/ra_grounding_examples_appendix.pdf}}}\;higher
\endgroup
\caption{Qualitative Align grounding examples on five unseen ICDAR2013 characters. Panels (a)--(e) show two left--right roots, one top--bottom root, one full enclosure, and one left--middle--right root. Each image overlays the glyph with the cosine-similarity map for one ground-truth IDS root slot; brighter colors indicate higher similarity, colored contours mark the deterministic Align region, and all panels share one scale.}
\label{fig:app-grounding-examples}
\end{figure}

The grounding study uses the formal handwriting checkpoint trained with 2,755 seen classes and images from unseen ICDAR2013 classes. Figure~\ref{fig:app-grounding-examples} shows five representative unseen ICDAR2013 examples: two left--right roots, one top--bottom root, one full enclosure, and one left--middle--right root.

Each response map compares the normalized projected feature at every location of the $8\times8$ layer-3 grid with the ground-truth root-child prototype. The examples illustrate coarse slot-wise response shifts across binary, enclosure, and three-part compositions. The middle-slot response for that character is less confined than its left and right responses, which is why these visualizations are evidence of coarse grounding rather than pixel-level localization.

The concentration measure is a ratio of positive response mass, and the lift it reports over the area baseline is consistent rather than driven by a few classes. For a target slot $k$ with cosine-similarity map $s_k(i,j)$ and binary rule mask $M_k(i,j)$, we quantify positive response mass inside the region as
\begin{equation}
Q_{\rm in}(k)=\frac{\sum_{i,j}M_k(i,j)[s_k(i,j)]_+}{\sum_{i,j}[s_k(i,j)]_+},
\end{equation}
where $[z]_+=\max(z,0)$ {(counting $\cos > 0$ as positive response and negative cosine values as non-responses)}. The corresponding mask-area fraction is the concentration expected from a spatially uniform positive response. We evaluate every test image for all 958 composite classes with an IDS root operator; the other 42 classes are atomic and have no root slot. After averaging over images and slots within each class, the class-balanced mean $Q_{\rm in}$ is 83.24\% (95\% class-bootstrap CI: 82.70--83.76), against a 49.07\% mean area fraction. The paired lift is 34.17 points (95\% CI: 33.66--34.66), 947 of 958 classes have positive lift, and a one-sided paired Wilcoxon test gives $W=451{,}714$ and $p<10^{-156}$. Because the masks come from IDS rules rather than human annotations, $Q_{\rm in}$ measures response concentration, not localization accuracy.

\subsection{{Manual Localization Validation and Boundary-Shift Sensitivity}}

{To verify that the deterministic rules in Table~\ref{tab:app-regions} genuinely localize radicals despite handwritten writer variation, we manually inspected rule-based slot segmentations on 7,628 HWDB characters. Overall, $87.13\%$ of character pixel area falls inside the correct rule-derived slot. Broken down by operator, the most frequent left--right layout ($42.23\%$ of characters) achieves $94.17\%$ in-slot pixel area, while the hardest semi-surrounding layout (upper-left enclosure, $4.58\%$ of characters) still reaches $76.13\%$. Minor spill-over across fixed boundaries is tolerated by design because Align performs masked pooling and contrastive alignment over region features rather than hard pixel segmentation.}

{We further tested sensitivity to the exact split ratios in Table~\ref{tab:app-regions} by shifting all slot boundaries by $\pm 2.5\%$ to $\pm 10\%$ on HWDB-2755. Recognition accuracy varies with a standard deviation of only $0.05$, showing that IDS-AAD does not depend on fine-tuned geometric constants.}

\section{Local Corruption Case Analysis}

Six individual cases, two per mechanism, let the aggregate curves be read against concrete recoveries. The main paper's \textsc{Robustness to Local Corruption} reports accuracy over 96,000 corrupted variants (72,000 across the three core tertiles plus 24,000 Extra-Severe) grouped by strength, and refers here for the per-tier breakdown and individual recovery cases.

\begin{figure}[t]
\centering
\includegraphics[width=0.78\columnwidth]{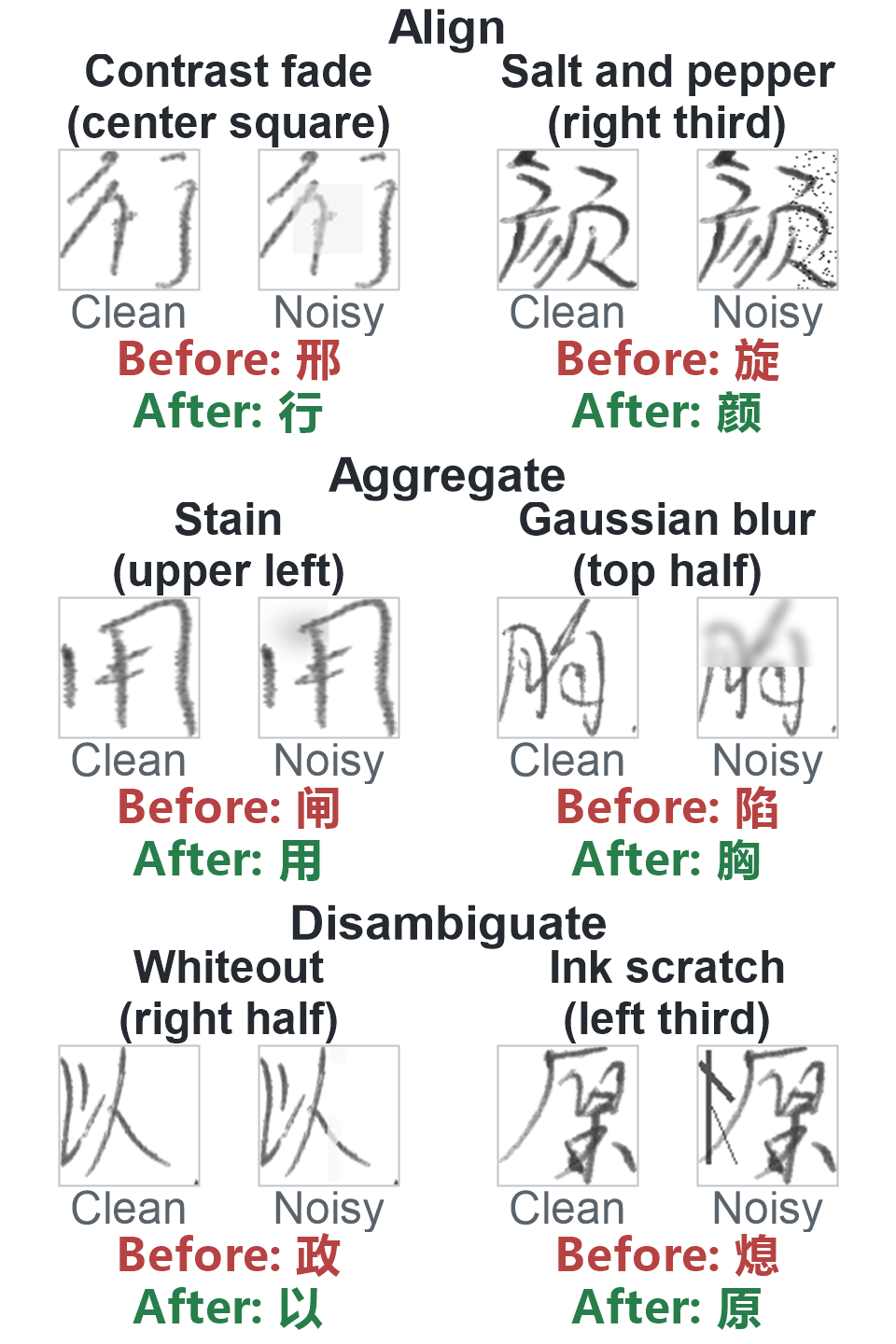}
\caption{Six strong correction cases under local corruption. Each pair shows the clean source (left) and corrupted variant (right); red and green denote before/after predictions. Cases span distinct noise types and positions, while the main paper reports aggregate strength groups. Align and Aggregate compare separately trained configurations; Disambiguate is same-checkpoint reranking.}
\label{fig:app-local-corruption-cases}
\end{figure}

Figure~\ref{fig:app-local-corruption-cases} makes the aggregate transitions concrete. Aggregation recovers targets under an upper-left stain and a severe top-half blur, consistent with recurring component evidence remaining usable when only part of a glyph is damaged. Align corrects center fading and right-side impulse noise by tying the surviving evidence to its IDS root slot. Same-checkpoint Disambiguate reverses the whole-character ranking under a mild right-half whiteout and a severe left-side ink scratch, favoring candidates whose slot evidence stays structurally compatible.

{To verify whether the $-0.67$-point dip of Align alone at the Severe tertile indicates fragility under extreme degradation, we constructed an Extra-Severe split by reusing the 72,000 corrupted variants (from the same 400 clean ICDAR2013 sources), doubling each variant's affected-region pixel residual relative to the clean image, and selecting the top 24,000 variants by local RMSE (lower bound $\mathrm{RMSE}=0.2017$, strictly above the Severe threshold $0.1192$). On this 24,000-variant Extra-Severe split, Align alone outperforms Aggregate by $+1.71$ points and the full IDS-AAD model gains $+2.60$ over Aggregate ($+4.39$ over Base; $+3.73$ overall across all 96,000 variants). Together with Disambiguate's recovery ($+0.69$) at the Severe tertile, the joint gain of Align and Disambiguate remains superadditive across every corruption level. Table~\ref{tab:app-local-corruption} reports the absolute accuracies across all four severity levels and the combined 96,000-variant benchmark, showing that the full IDS-AAD model leads at every tier ($85.87\%$ on Mild, $74.67\%$ on Moderate, $61.34\%$ on Severe, $58.99\%$ on Extra-Severe, and $70.22\%$ overall).}

\begin{table}[t]
\centering

\scriptsize
\setlength{\tabcolsep}{2.5pt}
\begin{tabular}{@{}lrrrrr@{}}
\toprule
Corruption & Base & Aggr. & Aggr.+Dis. & Aggr.+Align & Full \\
\midrule
Mild (24k)         & 82.20 & 83.76 & 83.99 & 84.99 & \textbf{85.87} \\
Moderate (24k)     & 69.53 & 73.45 & 73.46 & 73.79 & \textbf{74.67} \\
Severe (24k)       & 59.60 & 61.31 & 61.27 & 60.65 & \textbf{61.34} \\
Extra-Severe (24k) & 54.60 & 56.40 & 56.48 & 58.11 & \textbf{58.99} \\
\midrule
All (96k)          & 66.48 & 68.73 & 68.80 & 69.38 & \textbf{70.22} \\
\bottomrule
\end{tabular}
\caption{{Local corruption accuracy (\%) across the three core tertiles (72,000 variants) and the Extra-Severe split (24,000 variants). Text-reported deltas are computed before two-decimal rounding.}}
\label{tab:app-local-corruption}
\end{table}

\section{Additional Re-implemented Baselines and Protocol Notes}

Beyond CCR-CLIP$^\dagger$ and GRSTR$^\dagger$ reported across all training scales in the main paper, we re-implemented SideNet~\cite{Li2024SideNet}, JRED~\cite{Luo2025JRED}, and CoLa~\cite{Shi2025CoLa} under the unified HWDB zero-shot split ($m=500$) and IDS-text-only evaluation protocol. SideNet and CoLa do not release official code; moreover, CoLa's reported $68.59\%$ relies on rendering a glyph template for every candidate at test time, whereas our protocol uses IDS text alone without test-time glyph rendering. Table~\ref{tab:app-extra-baselines} compares these re-implemented runs at HWDB $m=500$. All remaining baselines in Tables~1 and 2 of the main paper lack official code or complete configurations for a faithful rerun and are quoted from their original papers. Table~\ref{tab:app-baseline-configs} summarizes the backbone, input preprocessing, data augmentation, IDS lexicon, training split, and model selection configurations---including protocol differences---for both re-implemented and quoted baselines.

\begin{table*}[t]
\centering

\small
\setlength{\tabcolsep}{6pt}
\begin{tabular}{@{}llr@{}}
\toprule
Method & Protocol / Notes & HWDB ($m=500$) \\
\midrule
SideNet$^\dagger$ & Re-implemented (5.10\% reported) & 11.01 \\
CoLa$^\dagger$ & Re-implemented, IDS text only (68.59\% w/ rendered glyphs) & 6.12 \\
JRED$^\dagger$ & Re-implemented (IDS-text protocol) & 21.44 \\
GRSTR$^\dagger$ & Re-implemented (IDS-text protocol) & 36.01 \\
\midrule
\textbf{IDS-AAD} & Full model & \textbf{38.60} \\
\bottomrule
\end{tabular}
\caption{Additional re-implemented baseline comparison on HWDB ($m=500$, accuracy \%).}
\label{tab:app-extra-baselines}
\end{table*}

\begin{table*}[t]
\centering
\scriptsize
\renewcommand{\arraystretch}{0.92}
\setlength{\tabcolsep}{2.5pt}
\sloppy\begin{tabular}{@{}p{2.35cm}p{2.15cm}p{1.65cm}p{2.25cm}p{3.35cm}p{3.35cm}p{1.55cm}@{}}
\toprule
Method & Backbone & Input & Augmentation & IDS / Structural Lexicon & Training Data \& Split & Model Sel. \\
\midrule
\multicolumn{7}{@{}l}{\textit{Re-implemented baselines under unified zero-shot splits}} \\
IDS-AAD (Ours) & ResNet-50 & $32^2\!\to\!128^2$ & None & CCR-CLIP 27,533-char IDS; heterogeneous graph & HWDB1.0--1.1 $\to$ ICDAR2013; CTW zero-shot splits & Fixed epoch \\
CCR-CLIP$^\dagger$ (Re-run) & ResNet-50 & $32\times32$ & None & 27,533-char IDS; linear IDS sequences & Same HWDB/CTW zero-shot splits & Fixed epoch \\
GRSTR$^\dagger$ (Re-run) & CCR-CLIP ResNet-b & $32^2\!\to\!128^2$ & None & RAN IDS dict.; directed radical-structure trees & Same HWDB/CTW zero-shot splits & Fixed epoch \\
SideNet$^\dagger$ ($m=500$) & ResNet-a-style (local) & $32\times32$ & Random affine ($\pm5^\circ$, $\le4\%$ shift, $0.95$--$1.05\times$) & IDS radical trees & Same HWDB zero-shot split ($m=500$) & Fixed epoch \\
JRED$^\dagger$ ($m=500$) & VGG-style CNN + SE & $64\times64$ & None & IDS-derived radical attribute prototypes & Same HWDB zero-shot split ($m=500$) & Fixed epoch \\
CoLa$^\dagger$ ($m=500$) & CNN + Slot Attn.; DINOv2 & $80\times80$ & Random affine ($\pm5^\circ$, $\le4\%$ shift, $0.95$--$1.05\times$) & IDS text only & Same HWDB zero-shot split ($m=500$) & Fixed epoch \\
\midrule
\multicolumn{7}{@{}l}{\textit{Quoted baselines from original papers (undisclosed items marked ``Not reported'')}} \\
DenseRAN (Quoted) & DenseNet & Not reported & Not reported & Radical-and-structure caption dictionary & HWDB1.0--1.1 $\to$ ICDAR2013 ($m$/1,000); CTW: Not reported & Not reported \\
HDE (Quoted) & ResNet-based CNN & Not reported & Not reported & Hierarchical decomposition embeddings & HWDB/ICDAR2013 \& CTW (random disjoint subsets) & Not reported \\
SD (Quoted) & ResNet-based CNN & Not reported & Not reported & 5-type stroke-seq.\ lexicon; support glyphs & HWDB first $m$ $\to$ ICDAR2013 last 1,000; CTW: Not reported & Not reported \\
CUE (Quoted) & DenseNet + non-local & Not reported & Not reported & IDS position-careless radical seqs.\ \& self-info. & HWDB first $m$ $\to$ ICDAR2013 last 1,000 & Not reported \\
STAR (Quoted) & Two ResNet encoders & Not reported & Not reported & Stroke \& radical decomposition dictionaries & HWDB first $m$ $\to$ ICDAR2013 last 1,000; filtered CTW (first $m$ / last 500) & Not reported \\
HierCode (Quoted) & ResNet-18 & Not reported & Not reported & Hierarchical binary codebook \& radical prototypes & HWDB first $m$ $\to$ ICDAR2013 last 1,000; CTW: Not reported & Not reported \\
FT-CLIP (Quoted) & Vision Transformer & Not reported & Not reported & IDS-derived formation trees & Same HWDB/CTW zero-shot splits & Not reported \\
EASA (Quoted) & ResNet-34; CLIP ViT-B/32 & Not reported & Not reported & IDS structural prototypes \& multimodal embeddings & HWDB1.0--1.1 $\to$ ICDAR2013 (2,755 seen / 1,000 unseen) & Not reported \\
\bottomrule
\end{tabular}
\caption{Per-method configuration comparison across re-implemented and quoted baselines. $\dagger$ denotes re-runs under unified zero-shot splits; quoted rows list only configurations explicitly reported in the original papers.}
\label{tab:app-baseline-configs}
\end{table*}

\section{{Runtime, Memory, and Scaling Analysis}}

{Table~\ref{tab:app-efficiency} summarizes parameter counts, graph scale, training throughput, inference latency, and peak GPU memory measured on a single RTX 4090 with matched batch size and hardware environment in the runtime benchmark. IDS-AAD contains $130.763\text{M}$ parameters in total ($31.381\text{M}$ vision ResNet-50, $7.604\text{M}$ IDS text encoder, and $91.779\text{M}$ HGT) and trains at $228.9\text{ images/s}$. The full 27,533-character heterogeneous graph has $55{,}990$ nodes and $415{,}360$ directed edges.}

{By module, Align adds $+0.0061 / +0.0064\text{ ms/image}$ and Disambiguate adds $+0.0746 / +0.0986\text{ ms/image}$ at 1,000 / 27,533 candidates. Because the IDS graph and entity prototypes are constructed offline, the full-$\mathcal V$ softmax runs only once per operator--slot region per image, and online matching scales linearly with the candidate count $|\mathcal C|$. Linearly extrapolating the $1.10\text{ GB}$ peak footprint at 27,533 candidates to the full GB18030 vocabulary of 97,680 characters yields approximately $3.90\text{ GB}$.}

\section{{Full-Lexicon Retrieval and Practical Applicability}}

To evaluate IDS-AAD beyond isolated-character benchmarks with fixed unseen test vocabularies, we conduct three additional studies summarized in Table~\ref{tab:app-practical}. (1) \textbf{Full-lexicon retrieval}: we expand the HWDB-2755 inference candidate set from the 1,000 unseen test classes to the full 27,533-character IDS lexicon (no public dataset contains test images for all 97,680 GB18030 characters). (2) \textbf{Historical rare-character recognition (M5HisDoc)}: we adopt the official M5HisDoc regular page split~\cite{Shi2023M5HisDoc} (2,000 training, 1,000 validation, and 1,000 test pages). Its IDS character index comprises 1,064,827 training samples across 12,725 classes and 538,823 test samples across 9,687 classes, of which 1,819 test classes do not appear in the training index; rare-character evaluation targets test characters with training frequency $< 5$. (3) \textbf{Controlled line-level OCR correction (PP-OCRv5)}: text-line crops from M5HisDoc official test pages are passed to the PP-OCRv5 server recognizer~\cite{Cui2025PaddleOCR3} (one recognition pass per line, exporting CTC character confidences). Excluding 3 pilot pages, 100 test pages are held out for threshold selection and the remaining 897 pages (45,468 text lines, 484,592 ground-truth characters) form the final evaluation set. A confidence threshold of $0.9$ is selected from $\{0, 0.3, 0.5, 0.7, 0.8, 0.9\}$ by validation CER. At low-confidence positions with available character predictions, predictions are replaced using IDS-AAD recognition results on official character boxes (190,186 positions re-recognized, $39.25\%$ of ground-truth characters); because this experiment uses ground-truth text alignment and official character localization, it serves as a controlled line-level correction study.

\begin{table*}[t]
\centering

\begin{minipage}[t]{0.45\textwidth}
\centering
\scriptsize
\setlength{\tabcolsep}{2.5pt}
\begin{tabular}{@{}lrrr@{}}
\toprule
Method & Lat.\ @ 1k & Lat.\ @ 27.5k & Mem @ 27.5k \\
 & (ms/img) & (ms/img) & (GB) \\
\midrule
GRSTR$^\dagger$ & 0.1574 & 0.1601 & 0.65 \\
CCR-CLIP$^\dagger$ & 0.1695 & 0.1739 & 0.99 \\
\textbf{IDS-AAD} & 0.2267 & 0.2549 & 1.10 \\
\bottomrule
\end{tabular}
\captionof{table}{Inference latency and peak GPU memory at 1,000 and 27,533 candidates (matched runtime setup and batch size on RTX 4090).}
\label{tab:app-efficiency}
\end{minipage}\hfill
\begin{minipage}[t]{0.52\textwidth}
\centering
\scriptsize
\setlength{\tabcolsep}{2.2pt}
\begin{tabular}{@{}lrrr@{}}
\toprule
Setting (Baseline) & Base. & IDS-AAD & Gain \\
\midrule
Full 27,533-char (GRSTR$^\dagger$) & 48.28\% & 58.95\% & +10.67 \\
M5HisDoc rare, $<5$ (GRSTR$^\dagger$) & 54.30\% & 61.39\% & +7.09 \\
PP-OCRv5 45.5k lines (PP-OCRv5) & 71.68\% & 82.79\% & +11.11 \\
\bottomrule
\end{tabular}
\captionof{table}{{Full-lexicon retrieval and practical applicability results (character accuracy \% and percentage-point gain).}}
\label{tab:app-practical}
\end{minipage}
\end{table*}

Across all three settings, IDS-AAD delivers substantial gains: $+10.67$ percentage points over re-implemented GRSTR$^\dagger$ under the 27,533-character candidate space, $+7.09$ percentage points on degraded historical rare characters in M5HisDoc, and improves overall character accuracy from $71.68\%$ to $82.79\%$ ($+11.11$ percentage points) when plugged into PP-OCRv5 for controlled line-level correction.

\section{Future Work}

This section states the one limitation we consider most consequential, and the direction we are taking to remove it.

The principal limitation is the fixed slot geometry: every region in Table~\ref{tab:app-regions} is a constant fraction of the unit box, so a slot only approximates the spatial support of a component instead of following it. Where the box and the true component disagree, the pooled region feature mixes in evidence from a neighboring part.

Our next step is to replace these constants with adaptive, image-conditioned slot boundaries. The IDS tree would still fix how many slots a character has and how they are arranged, but the extent of each slot would be predicted from the image, so that radical segmentation follows the component actually drawn. We plan to keep the current label-free setting: the deterministic boxes become an initialization and a regularizer rather than the final targets, and the slot extents are refined by the same retrieval objectives, without radical boxes or pixel masks.

\end{document}